%% file: iclr2027_conference.tex
\documentclass{article} 
\usepackage{iclr2027_conference,times}

\newif\ifarxiv
\newif\ifcameraready

\arxivtrue
\camerareadyfalse

\ifarxiv
    \iclrfinalcopy

\else
    \ifcameraready
        \iclrfinalcopy
    \fi
\fi

\input{math_commands.tex}

\usepackage{hyperref}
\usepackage{xspace}
\usepackage{graphicx} 
\usepackage{pifont}
\usepackage{xcolor}
\usepackage{booktabs}
\usepackage{colortbl}
\usepackage{multirow}
\usepackage{caption}
\usepackage{cleveref}
\usepackage{wrapfig}
\usepackage[most]{tcolorbox}
\usepackage{enumitem}
\definecolor{revisionblue}{HTML}{000000}
\newcommand{\revisionstyle}{\color{revisionblue}%
  \hypersetup{linkcolor=revisionblue,citecolor=revisionblue,urlcolor=revisionblue}}
\DeclareRobustCommand{\rev}[1]{{\revisionstyle #1}}
\newenvironment{revisionblock}{\begingroup\revisionstyle\ignorespaces}{\endgroup}
\definecolor{BlueBlack}{RGB}{36, 113, 163}
\hypersetup{
    colorlinks,
    linkcolor={red},
    citecolor={BlueBlack},
    urlcolor={BlueBlack}
}

\usepackage{url}

\title{%
  \ours: Tokens Meaningfully Aligned to Object Semantics
}

\author{
Shubham Dokania$^{1,2,3}$, Nhi Pham$^{1}$, Philipp Slusallek$^{2,3}$, Bernt Schiele$^{1}$, Jonas Fischer$^{1}$ \\
$^{1}$Max Planck Institute for Informatics, Saarland Informatics Campus, Germany \\
$^{2}$Saarland University, Saarland Informatics Campus, Germany \\
$^{3}$German Research Center for Artificial Intelligence (DFKI), Germany \\
\texttt{\{sdokania, nhipham, schiele, jofische\}@mpi-inf.mpg.de} \\
\texttt{philipp.slusallek@dfki.de}
}

\newcommand{\myparagraph}[1]{\vspace{2pt}\noindent{\bf #1}}
\newcommand{\ours}{\texttt{ToMATOS}\xspace}

\newcommand\shubham[1]{{\color{orange}SD: #1}}

\definecolor{rowours}{rgb}{0.753,0.816,0.753}    
\definecolor{rowhighlight}{rgb}{1,0.95,0.90}
\begin{document}

\newlength{\vspacebeforesection}
\setlength{\vspacebeforesection}{-2pt}
\newlength{\vspaceaftersection}
\setlength{\vspaceaftersection}{-4pt}

\definecolor{kfframe}{HTML}{C8602C}
\definecolor{kfback}{HTML}{FBF3EE}

\newtcolorbox{keyfindings}{
  enhanced, breakable,
  colback=kfback, colframe=kfframe,
  boxrule=1pt, arc=4pt,
  left=6pt, right=6pt, top=2pt, bottom=2pt,
}

\maketitle

\ifarxiv
    \fancyhead{}
    \renewcommand{\headrulewidth}{0pt}
\fi

{
\begin{center}
\vspace{-10pt}
\includegraphics[width=0.99\linewidth]{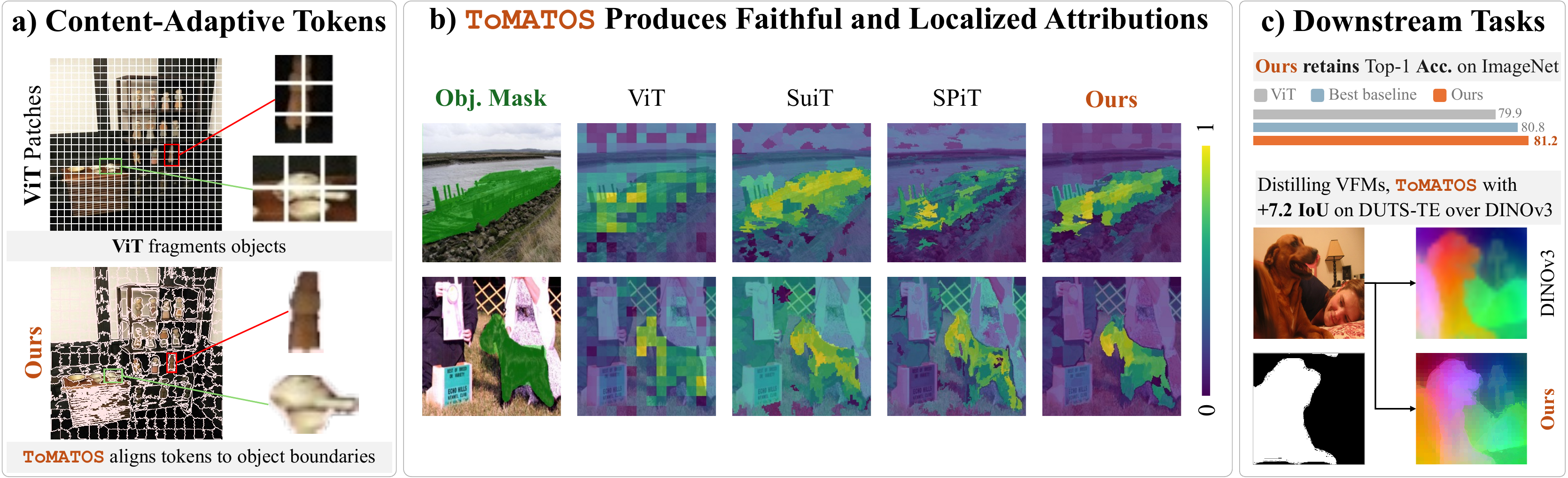}
\captionsetup{type=figure}
\caption{\textbf{We introduce \ours{}, a content-adaptive tokenization method that aligns tokens to object and part boundaries.}
\textbf{(a)} Standard ViT patches cut across boundaries and fragment objects, whereas \ours{} tokens follow them.
\textbf{(b)} Since each token corresponds to a coherent region, attributions computed over \ours{} tokens are \emph{faithful} and \emph{localized}: they cover the object instead of scattering over a patch grid (ViT) or bleeding into the background (SuiT, SPiT).
\textbf{(c)} \ours{} retains ImageNet Top-1 accuracy and, when used as a distillation student, improves TokenCut Segmentation results by $+7.2$ over its DINOv3 teacher.}
\label{fig:teaser}
\end{center}
}

\begin{abstract}
Fixed-grid tokenization in vision transformers partitions images independent of their visual structure and disregard visual boundaries. This mismatch to actual image semantics limits their representation ability, with information of different object and background features bleeding into a single token. We introduce \ours{}, an efficient, differentiable tokenization framework that represents images using content-adaptive region tokens with granular control. \ours{} combines a lightweight feature extractor with a GPU-efficient feature clustering, resulting in a flexible and semantically meaningful tokenizer. We evaluate \ours{} on supervised image classification and distilled vision foundation models of DINO variants over zero-shot segmentation tasks. \rev{In experiments \ours{} demonstrates improved boundary alignment and attribution faithfulness, while retaining classification accuracy}. Notably, distilled region-token models outperform their foundation-model teachers, e.g. DINOv3, \rev{and their corresponding patch-student} on sematic tasks highlighting the benefits of region-based tokens. Code will be available at \url{https://github.com/shubham1810/ToMATOS/}
\end{abstract}

\input{sections/1_introduction}

\input{sections/2_related_work}
\input{sections/3_method}
\input{sections/4_experiments}
\input{sections/5_conclusion}

\section{Acknowledgement}
Funded in part by the Deutsche Forschungsgemeinschaft (DFG, German Research Foundation) -- GRK 2853/1 “Neuroexplicit Models of Language, Vision, and Action” - project number 471607914.

\newpage

\ifarxiv
\fi

\bibliography{iclr2027_conference}
\bibliographystyle{iclr2027_conference}

\clearpage
\appendix
\input{sections/6_appendix}


\end{document}

%% file: math_commands.tex
\usepackage{amsmath,amsfonts,bm}

\def\eqref#1{equation~\ref{#1}}

\def\1{\bm{1}}

\DeclareMathAlphabet{\mathsfit}{\encodingdefault}{\sfdefault}{m}{sl}
\SetMathAlphabet{\mathsfit}{bold}{\encodingdefault}{\sfdefault}{bx}{n}



%% file: sections/1_introduction.tex
\section{Introduction}
\vspace{\vspaceaftersection}

Vision Transformers (ViTs) represent images as sets of tokens, and how these tokens are formed directly affects the representations learned downstream. The standard approach divides an image into a regular grid of non-overlapping patches and embeds each patch into a token. This design is simple and efficient, supporting increasingly powerful vision foundation models such as the DINO family~\citep{oquab2023dinov2, simeoni2025dinov3}. However, the grid is fixed independently of image content: a patch can cross object boundaries and mix different visual structures, while a coherent region can span multiple patches. Thus, although patch tokens can encode rich semantics, their spatial support is determined by an arbitrary grid rather than by the image structures they represent.

\rev{Self-attention shares context across the image. The spatial support of each token still determines where a token-level mask or attribution can change when mapped back to pixels.} When an entity (e.g., an object) is distributed across several patches, its representation is spread across multiple tokens rather than encoded by a coherent spatial unit. Thus, token-level attribution can produce fragmented explanations that do not clearly correspond to the underlying image content. This motivates a natural design goal where \emph{tokens should adapt to image content and correspond to coherent visual regions.} Region-aligned tokens can reduce the mixing of unrelated content within each token while providing a direct spatial correspondence between representations and the structures they encode.

Prior work has explored content-adaptive tokenization using various methods spanning superpixels, learned boundaries, and hierarchical clustering~\citep{lew2024superpixel, aasan2024spitting, aasan2025dht, chen2025subobjectlevel}. However, existing approaches often sacrifice properties needed for end-to-end representation learning. Some rely on hand-crafted or CPU-based segmentation procedures that are decoupled from the learned features~\citep{lew2024superpixel}; others use separate boundary predictors~\citep{chen2025subobjectlevel} or non-differentiable grouping operations~\citep{aasan2024spitting}, preventing gradients from jointly shaping the regions and their representations. Hierarchical approaches further lack direct control over the number of resulting tokens~\citep{aasan2025dht}. These limitations make it difficult to simultaneously obtain content-adaptive tokens that are efficient to compute, trainable end-to-end, compatible with standard vision architectures, and controllable at inference time.

To address this, we introduce \ours, a content-adaptive tokenization framework that constructs spatially coherent region tokens while retaining the simplicity and flexibility of the standard ViT interface. \ours combines learnable dense image features with a differentiable region estimation. Inspired by non-iterative superpixel clustering, our tokenizer efficiently constructs regions directly on the GPU and replaces hard pixel-to-region assignments with soft assignments, making the tokenization differentiable. Notably, our representation provides \emph{direct control over token count} rather than obtaining an implicitly determined number of regions from a learned boundary map or hierarchical criterion.
This enables the token granularity to be adjusted independently of the input resolution and downstream computational budget. In addition to constructing semantic image regions, \ours can retain strong visual representations of modern foundation models. Distilling dense representations from the DINO family into our region-token architecture provides both semantic features and spatially coherent regions. 

We evaluate \ours from both the representation-learning and interpretability perspectives. Across supervised image classification, zero-shot segmentation, and one-shot segmentation, we examine if content-adaptive region tokens provide useful downstream representations with better interpretability, i.e, more localized and faithful explanations of model predictions. 
We complement these results with systematic study of the relationship between token count, spatial granularity, latency, and downstream performance, demonstrating how \ours exposes an explicit accuracy-efficiency trade-off that is difficult to obtain with existing adaptive tokenization methods. In summary, our contributions are:
\begin{itemize}
    \item \textbf{Learning region-aligned visual representations.} We introduce \ours, a GPU-efficient, differentiable tokenizer that constructs spatially coherent regions directly from learned image features, enabling region-aligned tokens without sacrificing the standard ViT compatibility or downstream classification performance.
    \item \textbf{Improved semantic alignment and attribution.} We demonstrate stronger alignment of token boundaries with semantic feature edges, more localized class explainations and attribution faithfulness compared with the evaluated path-based and adaptive tokenizers.
    \item \textbf{Foundation-model representations with adaptive tokens.} We transfer dense representations from DINO-family vision foundation models into our region-token architecture and evaluate their structure alignment capabilities in zero-shot and one-shot segmentation tasks.
\end{itemize}

%% file: sections/2_related_work.tex
\vspace{\vspacebeforesection}
\section{Related Work}
\vspace{\vspaceaftersection}


\myparagraph{Patch-based Tokenization.} ViTs~\citep{dosovitskiy2021an} partition an image into non-overlapping patches, which are essentially a fixed-size grid of visual tokens. This simple design has been widely used, notably in vision foundation models such as DINO~\citep{caron2021emerging,oquab2023dinov2,simeoni2025dinov3}, whose patch features emergently encode rich semantics. Nevertheless, the fixed grid determines the spatial boundary of each token independently of image content, and thus a single object can be split into many redundant tokens. 
\ours moves away from this fixed spatial grid of visual tokens and instead represents image tokens as content-adaptive local regions, which directly translates to improved performance on zero-shot segmentation (c.f. Sec.~\ref{sec:exp_segmentation}).

\myparagraph{Superpixel Tokenization.} Recent works have explored representing visual tokens as adaptive image regions. 
SPiT~\citep{aasan2024spitting} decouples tokenization from feature extraction and derives regions through a hierarchy of parallel graph edge contractions over pixel features, but relies on discrete clustering for region assignment. SuiT~\citep{lew2024superpixel} instead aggregates pixel-level local and positional features within superpixels obtained from Fast-SLIC, which relies on CPU-based computation. 
SPFormer~\citep{mei2025spformer} learns soft pixel-superpixel associations with bidirectional cross-attention inside the network, but its iterative association step is computationally heavy.
EPOC~\citep{chen2025subobjectlevel} learns object boundaries with a lightweight network and applies watershed segmentation to obtain subobject regions, requiring a separately trained boundary predictor and a non-differentiable segmentation step.
 $\partial$HT~\citep{aasan2025dht} builds a hierarchy of visual regions through graph-based feature aggregation and merging, introducing differentiable token embeddings for end-to-end training, but does not provide direct control over the number of resulting regions.  
These approaches share the goal of aligning token boundaries with image content, yet each relies on a discrete or multi-stage region formation step that limits end-to-end differentiability, efficiency, or granular control. \ours addresses these limitations by integrating region formation directly into a differentiable tokenizer with GPU-efficient clustering and explicit token count control.


\myparagraph{Interpretability and Faithfulness of Visual Tokens.} Prior work has investigated whether visual representations provide \emph{faithful} and \emph{interpretable} explanations of model decisions~\citep{aasan2024spitting, bousselham2025legrad, otsuki2024layer, ribeiro2016should}. Emergent attention maps of self-supervised ViTs~\citep{oquab2023dinov2, simeoni2025dinov3} provide a \emph{direct} view of token-level attributions, yet these tokens cannot represent object boundaries more precisely than the patch grid itself. Post-hoc attribution methods, e.g., LeGrad~\citep{bousselham2025legrad}, instead estimate how much individual input regions contribute to a model's prediction. We evaluate token attributions for both spatial localization and faithfulness, and compare against established region-based attribution protocols~\citep{aasan2024spitting}. 
We evaluate these attributions for both spatial localization and faithfulness, and compare against established region-based attribution protocols~\citep{aasan2024spitting}.

%% file: sections/3_method.tex
\vspace{\vspacebeforesection}
\section{Method}
\label{sec:regtok_method}
\vspace{\vspaceaftersection}

\begin{figure}[ht!]
\centering
\includegraphics[width=\linewidth]{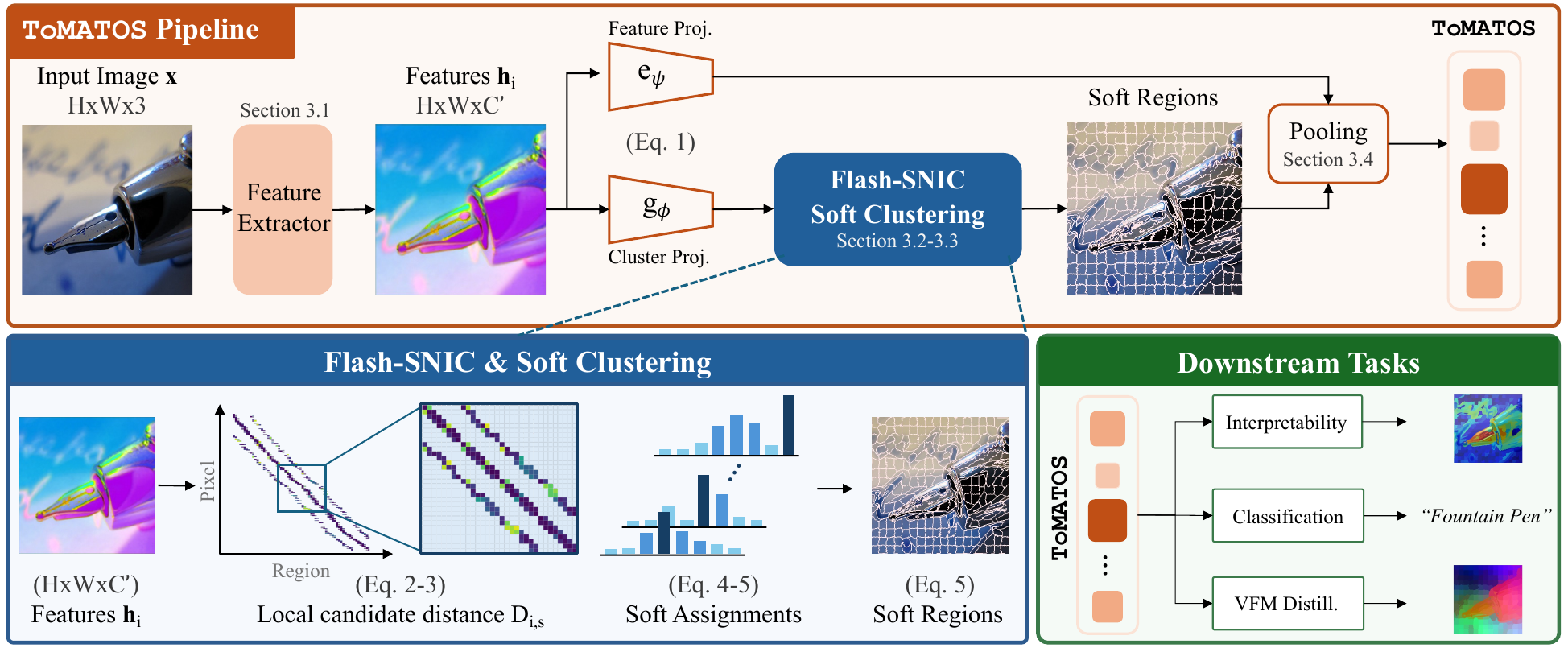}
\caption{\textbf{Overview of \ours{}.}
\textbf{Top:} Our pipeline includes a lightweight feature extractor mapping the input image $\mathbf{x}$ to dense features $\mathbf{h}_i$, which are projected into clustering features $\mathbf{f}_i$ and token features $\mathbf{v}_i$ (Sec.~\ref{sec:regtok_formulation}, Eq.~\ref{eq:regtok_features}). Flash-SNIC partitions the image into $K$ soft regions in clustering-feature space, and pooling within each region yields \ours{} tokens (Sec.~\ref{sec:regtok_regions}--\ref{sec:regtok_representations}).
\textbf{Bottom left:} Flash-SNIC grows regions from lattice seeds via local parallel label propagation. Candidate distances $D_{i,s}$ are converted into entropy-regularized soft assignments and sparse pixel-to-region associations $\mathbf{A}$, making the partition differentiable (Eqs.~\ref{eq:regtok_distance}--\ref{eq:regtok_association}).
\textbf{Bottom right:} the resulting tokens plug into standard transformer backbones, while $\mathbf{A}$ maps token features back to pixels for region-aligned attributions and dense vision foundation model (VFM) distillation.} 
\vspace{-10pt}
\label{fig:method}
\end{figure}

Fixed-grid tokenization ties each visual token to a predetermined spatial partition. A token thus can aggregate pixels across visual boundaries, while a coherent image region may be fragmented across several tokens. We introduce \ours{}, an efficient content-adaptive tokenizer. Given an input image and desired number of regions, \ours{} first extracts lightweight features from an input image \cref{sec:regtok_formulation} and then efficiently constructs a spatial partitioning of these features according to feature similarity \cref{sec:regtok_regions,sec:regtok_associations}. Lastly, initial representations within a region are aggregated and define a region-level token representations \cref{sec:regtok_representations}.
We provide an overview in \cref{fig:method}.

\vspace{\vspacebeforesection}
\subsection{From Images to Spatial Features}
\label{sec:regtok_formulation}
\vspace{\vspaceaftersection}
Let an image be a signal $\mathbf{x}:\mathcal{V}\to\mathbb{R}^{3}$ on the grid graph $G=(\mathcal{V},\mathcal{E})$, where $|\mathcal{V}|=N=HW$ and edges join horizontally or vertically adjacent pixels. A labeling $L:\mathcal{V}\to\{1,\ldots,K\}$ defines regions $\mathcal{R}_k=\{i:L_i=k\}$, whose nonempty members partition the image. Tokenization associates each region with a descriptor $\mathbf{t}_k\in\mathbb{R}^{D}$ ($D$ being the feature dimension of the transformer). Unlike a fixed patch grid, this representation permits different region shapes and areas at the same token budget.
A lightweight convolutional encoder produces features $\mathbf{h}_i=f_\theta(\mathbf{x})_i$ at the input resolution. Separate projections yield clustering features and features for token construction:
\begin{equation}
    \mathbf{f}_i=g_\phi(\mathbf{h}_i),
    \qquad
    \mathbf{v}_i=e_\psi(\mathbf{h}_i)+\mathrm{PE}(\mathbf{p}_i),
    \label{eq:regtok_features}
\end{equation}
where $\mathbf{p}_i=(y_i,x_i)$ is the pixel position, $\mathbf{f}_i\in\mathbb{R}^{C'}$, and $\mathbf{v}_i\in\mathbb{R}^{c}$ where $C'$ and $c$ are the channel dimensions for the clustering projection feature and the token construction feature respectively. The Fourier positional encoding $\mathrm{PE}$ is evaluated at normalized coordinates before aggregation, allowing a region descriptor to retain information about its spatial support.

\vspace{\vspacebeforesection}
\subsection{Flash-SNIC: Efficiently learning input-aware image partitioning}
\label{sec:regtok_regions}
\vspace{\vspaceaftersection}

Based on the previously defined spatial features, we next assign pixels to a partitioning of the image into local regions. For that, we use local label propagation, inspired by the region-growing approach of SNIC (Simple Non-Iterative Clustering) \citep{achanta2017snic}. We define initial seeds distributing on an aspect-ratio-aware lattice.  Let $s_k$ denote the pixel of seed $k$, The assignment cost of pixel $i$ to seed $k$ combines feature similarity and spatial proximity as
\begin{equation}
    d(i,k)=\|\mathbf{f}_i-\mathbf{f}_{s_k}\|_2^2
    +\frac{m^2}{S^2}\|\mathbf{p}_i-\mathbf{p}_{s_k}\|_2^2,
    \label{eq:regtok_distance}
\end{equation}
where $S=\max(1,\lfloor\sqrt{N/K}\rfloor)$ is the region spacing and $m$ controls compactness. Smaller $m$ permits stronger adherence to appearance; larger $m$ favors spatially compact regions.
Initially, only the seeds carry labels. At sweep $t$, pixel $i$ considers its current label and the valid labels of its four neighbors, collected in $\mathcal{C}_i^{(t)}$. The parallel update is
\begin{equation}
    \ell_i^{(t+1)}\in
    \operatorname*{arg\,min}_{k\in\mathcal{C}_i^{(t)}} d(i,k),
    \label{eq:regtok_propagation}
\end{equation}
retaining the current label on ties and leaving a pixel unassigned when its candidate set is empty. Thus, labels are introduced through graph adjacency, and an assigned pixel changes label only when its cost decreases. The parallel operations are implemented in a fast triton kernel~\citep{yang2025sparse,yang2026flash} with a fixed-budget in our \emph{Flash-SNIC}. 
\rev{Any remaining unassigned pixel is attached to the spatially nearest seed. An unassigned pixel accepts a labelled four-neighbour, and an assigned pixel remains labelled. Coverage therefore requires at most $\max_i\min_k\|\mathbf p_i-\mathbf p_{s_k}\|_1$ iterations in pixel coordinates. In our experiments, all pixels are labelled well within the allocated iterations due to the minimum iterations setup. Subsequent iterations can still refine the labelling $\ell$.}

\vspace{\vspacebeforesection}
\subsection{Differentiable Region Assignments}
\label{sec:regtok_associations}
\vspace{\vspaceaftersection}
To learn a model together with the tokenizer end-to-end, the pixel to region assignment needs to be differentiable.
The discrete labels above are not differentiable. To recover a gradient path to the feature stem we thus instead build a soft assignment. We collect the labels in a $3\times3$ window around pixel $i$ into nine candidate slots $I_{i,1},\ldots,I_{i,9}$, retaining repeated labels and replicating border pixels. Let $D_{i,s}=d(i,I_{i,s})$. We then define the soft assignment as an entropy-regularized local decision
\begin{equation}
    \mathbf{Q}_i=
    \operatorname*{arg\,min}_{\mathbf{a}\in\Delta^8}
    \left\{\sum_{s=1}^{9}a_sD_{i,s}
    +\tau\sum_{s=1}^{9}a_s\log a_s\right\},
    \label{eq:regtok_entropy}
\end{equation}
where $\Delta^8=\{\mathbf{a}\in\mathbb{R}_{\geq0}^{9}:\sum_s a_s=1\}$,  $\tau>0$. Its solution $Q$ and pixel-to-region association $A$ are
\begin{equation}
    Q_{i,s}=\frac{\exp(-D_{i,s}/\tau)}
    {\sum_{r=1}^{9}\exp(-D_{i,r}/\tau)},\quad
    A_{k,i}=\sum_{s=1}^{9}Q_{i,s}\,\mathbf{1}[I_{i,s}=k].
    \label{eq:regtok_association}
\end{equation}
The matrix $\mathbf{A}\in\mathbb{R}^{K\times N}$ is non-negative, sparse, and column-stochastic, with at most nine non-zero entries per pixel. Because the softmax operates on the candidate slots, repeated labels contribute their combined probability mass. Candidate indices are held fixed during differentiation, while their weights remain differentiable with respect to the clustering features. If all candidates identify the same region, the association is exactly one regardless of the distances. Assignment learning is therefore concentrated near boundaries where different regions compete. 
\rev{A $3\times3$ window covers all immediately adjacent labels. Interior pixels still receive gradients through pooled token content. Updates to the shared stem also affect their assignment costs in subsequent forward passes.}
The soft-assignments can be converted to discrete labels at any time with $L_i=I_{i,\operatorname*{arg\,max}_s Q_{i,s}}$.

\vspace{\vspacebeforesection}
\subsection{Region representations}
\label{sec:regtok_representations}
\vspace{\vspaceaftersection}
A simple aggregation would summarize a region without explicitly preserving its internal spatial arrangement. To retain this arrangement, we adapt the bounding-box resampling and learned background blending of $\partial$HT \citep{aasan2025dht} in our framework.

\paragraph{Learnable Box Pooling.} Let $B_k$ denote the tight axis-aligned box of $\mathcal{R}k$, and $\mathcal{S}{B_k}$ bilinearly sample it on a fixed $P\times P$ lattice. Applying $\mathcal{S}_{B_k}$ to the feature map and region indicator gives
\begin{equation}
    \mathbf{P}_k=\mathcal{S}_{B_k}(\mathbf{V}),
    \qquad
    M_k=\mathcal{S}_{B_k}(\mathbf{1}[L=k]).
    \label{eq:regtok_box_sampling}
\end{equation}
Here, $M_k\in[0,1]^{P\times P}$ is occupancy under bilinear sampling. A learned scalar $\beta=\operatorname{sigmoid}(b)$ controls the contribution of the area outside the region:
\begin{equation}
    \begin{split}
    \widetilde{\mathbf{P}}_k={}&M_k\odot\mathbf{P}_k
    +(1-M_k)\odot
    \big[\beta\mathbf{P}_k+(1-\beta)\mathbf{m}\big],
    \end{split}
    \label{eq:regtok_box_blending}
\end{equation}
where $\mathbf{m}\in\mathbb{R}^{c\times P\times P}$ is a learned background prototype shared across regions. This preserves region content while learning how much surrounding context to retain. A linear readout produces the token:
\begin{equation}
    \mathbf{t}_k=\mathbf{W}_{\mathrm{box}}
    [\operatorname{vec}(\widetilde{\mathbf{P}}_k)\,\Vert\,\boldsymbol{\gamma}_k]
    +\mathbf{b}_{\mathrm{box}},
    \label{eq:regtok_box_projection}
\end{equation}
where the optional descriptor $\boldsymbol{\gamma}_k$ collects occupancy, an absolute position histogram, or normalized box geometry. These descriptors retain shape and extent information that resampling alone may discard. Box pooling is differentiable through feature values and learned parameters, while its hard memberships and box coordinates are treated as fixed.



The retained associations $A$ also map output token features $\mathbf{Z}\in\mathbb{R}^{K\times D}$ back to pixel space:
\begin{equation}
    \mathbf{u}^{\mathrm{hard}}_i=\mathbf{z}_{L_i},
    \qquad
    \mathbf{U}^{\mathrm{soft}}=\mathbf{A}^{\top}\mathbf{Z}.
    \label{eq:regtok_unpooling}
\end{equation}
Hard/discrete allocation is piecewise constant on the regions, so output discontinuities can occur only along region boundaries. Soft allocation interpolates among the local candidate regions and reduces to a gather where all candidates coincide. Both preserve an explicit correspondence between pixel locations and token features without reconstructing a regular patch grid.


%% file: sections/4_experiments.tex
\input{sections/experiment_tables}
\providecommand{\ours}{Ours}

\section{Experiments}
\label{sec:experiments}

We evaluate whether \ours{} aligns with meaningful visual units while maintaining task performance.
 We first evaluate downstream performance of our tokenizer on image classification and compare latency with other region-based tokenizers (c.f. Sec.~\ref{sec:exp_classification}). We then examine if the learned tokens align with semantically meaningful regions in Sec.~\ref{sec:exp_interpretability}. This includes attribution faithfulness, localization, and token boundary alignment with foundation-model semantic boundaries. Then we look at the transfer of foundation representations to region tokens, using frozen-feature segmentation to assess spatial grouping and correspondence (\cref{sec:exp_segmentation}).
Finally, in \cref{sec:exp_token_efficiency}, we study the accuracy--computation trade-off obtained by changing token count and image resolution, showing that \ours{} is computationally efficient despite non-grid token shapes.

\paragraph{Experimental Setup.}
We compare Small and Base ViT backbones for supervised classification and attribution, and Base encoders for foundation-model transfer. Comparisons distinguish supervised models from frozen DINO teachers and their distilled \ours{} counterparts. Classification uses $224\times224$ inputs unless specified otherwise. Semantic-boundary evaluation uses \rev{the training compactness of \ours{} ($m=0.3$ for Small and $m=0.7$ for Base)} and approximately matched token budgets, with realized counts reported explicitly. \rev{Classification latency includes tokenization and encoder inference. End-to-end TokenCut timings also include segmentation.} The latency configuration and remaining evaluation details are collected in Appendix~\ref{app:training} and ~\ref{app:evaluation}.
\vspace{\vspacebeforesection}
\subsection{Image Classification}
\label{sec:exp_classification}
\vspace{\vspaceaftersection}
We test whether region tokens retain discriminative image representations on ImageNet-1K~\citep{russakovsky2015imagenet}, comparing \ours{} with ViT and DeiT (distilled) ~\citep{dosovitskiy2021image,touvron2021training}, SuiT~\citep{lew2024superpixel}, SPiT~\citep{aasan2024spitting}, and $\partial$HT~\citep{aasan2025dht}. Table~\ref{tab:exp_classification} reports top-1 and $k$-nearest-neighbour (kNN) accuracy for Small and Base models. ImageNet-ReaL~\citep{beyer2020imagenetreal} evaluates revised annotations of the original validation images, while the matched-frequency ImageNet-v2 split~\citep{recht2019imagenetv2} tests independently collected images. These evaluations reuse the trained encoders without additional backbone training. Full code of $\partial$HT was not available, their reported results are marked separately and make for limited comparability.

\input{tabs/main/classification}

\textbf{Results.}
Region-based tokenizers are on-par on the Image-classification task, with \ours often \rev{slightly} outperforming the other approaches \rev{while maintaining simial scores as the patch baselines}. The top-1 accuracy results on ImageNet-1K, ImageNet-ReaL, and ImageNet-V2 show a similar pattern, while kNN results are less uniform, with SuiT outperforming \ours{} at Base capacity. \rev{At the fastest setting for each model, \ours{} outperforms other adaptive tokenizers significantly due to the architecure design and GPU-compatible execution.} Thus, the spatial benefits of region tokenization coexist with competitive supervised recognition, without a consistent advantage on every classification measure. 
\begin{keyfindings}
\emph{Overall, \ours \rev{maintains} or improves top-1 accuracy over patch ViT and other adaptive tokenizers at both model sizes while \rev{significantly} reducing inference latency relative to adaptive tokenizers.}
\end{keyfindings}
\vspace{\vspacebeforesection}
\subsection{Interpretability and Semantic Alignment}
\label{sec:exp_interpretability}
\vspace{\vspaceaftersection}
\begin{figure}[t]
    \centering
    \includegraphics[width=0.90\linewidth]{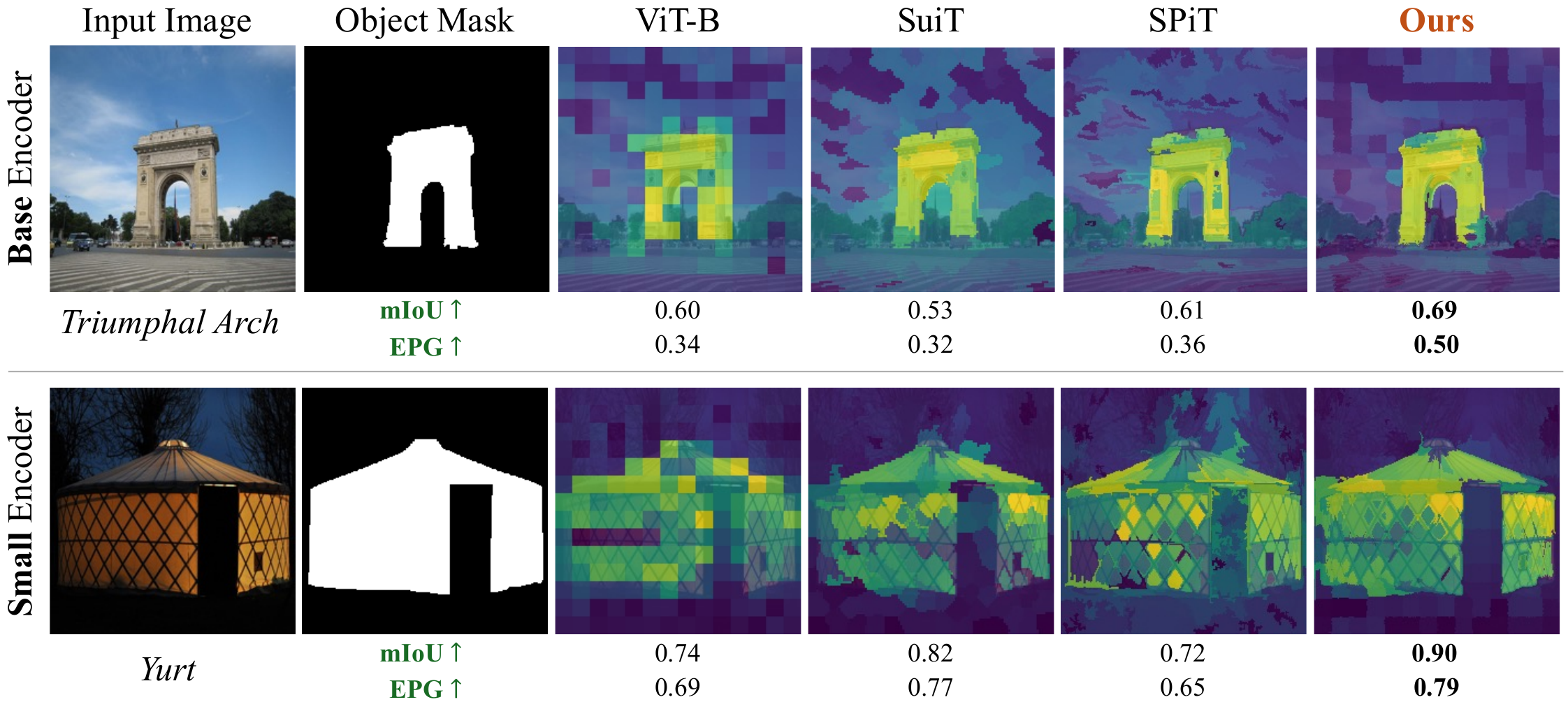}
    \caption{\textbf{\ours{} produces more localized attributions.}
LeGrad attribution maps for the target class on ImageNet-Segmentation images, using Base (top) and Small (bottom) encoders. Per-image binary mIoU and EPG (\cref{sec:exp_interpretability}) are reported below each map. Patch-grid attributions (ViT-B) are coarse and extend beyond the object, while superpixel-based tokenizers (SuiT, SPiT) better follow object boundaries but retain background evidence. \ours{} concentrates attribution on the annotated object with minimal background response, yielding the highest mIoU and EPG in both examples and reflecting the localization gains in~\cref{tab:exp_interpretability}. See Appendix~\ref{app:qualitative} for more visualizations.}

\label{fig:interpretability}
\end{figure}

We evaluate three complementary properties: whether attributed content affects the classifier's output, whether class evidence localizes to the annotated object, and whether token boundaries follow changes in a common foundation representation. The first two use LeGrad~\citep{bousselham2024legrad} as attribution method; the third evaluates the token partitions directly, all summarized in \cref{tab:exp_interpretability}. \rev{Each model's best configuration is selected on the best score for a held-out set during inference.}

\input{tabs/main/intepretability}

\textbf{Attribution Faithfulness.}
On ImageNet-1K validation images where all models are in agreement of the predictions, we evaluate comprehensiveness and sufficiency through pixel-space perturbations, following the protocol considered in SPiT~\citep{aasan2024spitting}. Comprehensiveness measures the target-class confidence drop after removing highly attributed content. Sufficiency measures the drop when only that content is retained. We use mean-colour occlusion and area fractions $Q=\{0.01,0.05,0.2,0.5\}$, \rev{using common nominal fractions across tokenizers. Ties in the attribution maps can change the realized area}. The class being explained is also used to score the perturbed images and is held fixed throughout the perturbations.

\vspace{5mm}

\textbf{Attribution Localization.}
We compare target-class LeGrad attribution maps with annotated masks from $4\,276$ images in ImageNet-Segmentation (IN-Seg)~\citep{guillaumin2014imagenet}. The energy-based pointing game (EPG) measures the fraction of positive attribution energy inside the foreground~\citep{rao2023studying}. Foreground IoU, binary mIoU, and pixel accuracy evaluate thresholded maps; binary mean IoU averages foreground and background IoU. These metrics measure spatial localization, complementing the perturbation-based evaluation.

\paragraph{Semantic-Boundary Alignment.}
We compare token borders with feature edges from a fixed TIPSv2-L/14--AnyUp reference on ImageNet-Segmentation~\citep{cao2026tipsv2,wimmer2026anyup}. Reference features are extracted at 448-pixel resolution and $\ell_2$-normalized after upsampling. Edges are defined by thresholding each pixel's maximum cosine dissimilarity to its four-connected neighbours at the per-image 90th percentile. We report boundary precision (SB-P), recall (SB-R), and F-score (SB-F), averaged over images, using a two-pixel Chebyshev matching tolerance on the common evaluation grid. These scores provide feature-based proxies for semantic alignment. Full definitions and evaluation details are provided in Appendix~\ref{app:semantic-boundary-alignment}.

\textbf{Results.}
\ours{} achieves the highest comprehensiveness at both model sizes, exceeding the next-best method by 3.19 points for Small and 3.26 points for Base. EPG also improves by 3.65 and 2.22 points, respectively. The Base model leads all reported localization metrics; Small leads EPG and pixel accuracy while remaining close to SuiT in foreground and binary mean IoU. SuiT performs better in in suffiency, indicating that the content selected by \ours{} is consequential when removed but does not preserve the prediction as well when shown in isolation. Since perturbation scores also depend on the classifier's confidence and response to occlusion, we interpret them jointly with localization rather than as an accuracy-independent ranking of models.

At the main boundary setting, \ours obtain a higher SB-F score than all other methods; SPiT attains higher recall while \ours{} improves precision. \ours{} leads SB-F among the available baselines at every reported budget under TIPSv2 with AnyUp at both resolutions. 
\vspace{5mm}
\begin{keyfindings}
\emph{Overall, \ours aligns token boundaries more closely with semantic feature edges and concentrates class evidence within the target object, with improved comprehensiveness.}
\end{keyfindings}
\vspace{\vspacebeforesection}

\subsection{Improving Foundation Representations with Region Tokens}
\label{sec:exp_segmentation}
\vspace{\vspaceaftersection}

\input{tabs/main/segmentation}
\begin{wrapfigure}{r}{0.49\linewidth}
    \vspace{-10pt}
    \centering    \includegraphics[width=0.99\linewidth]{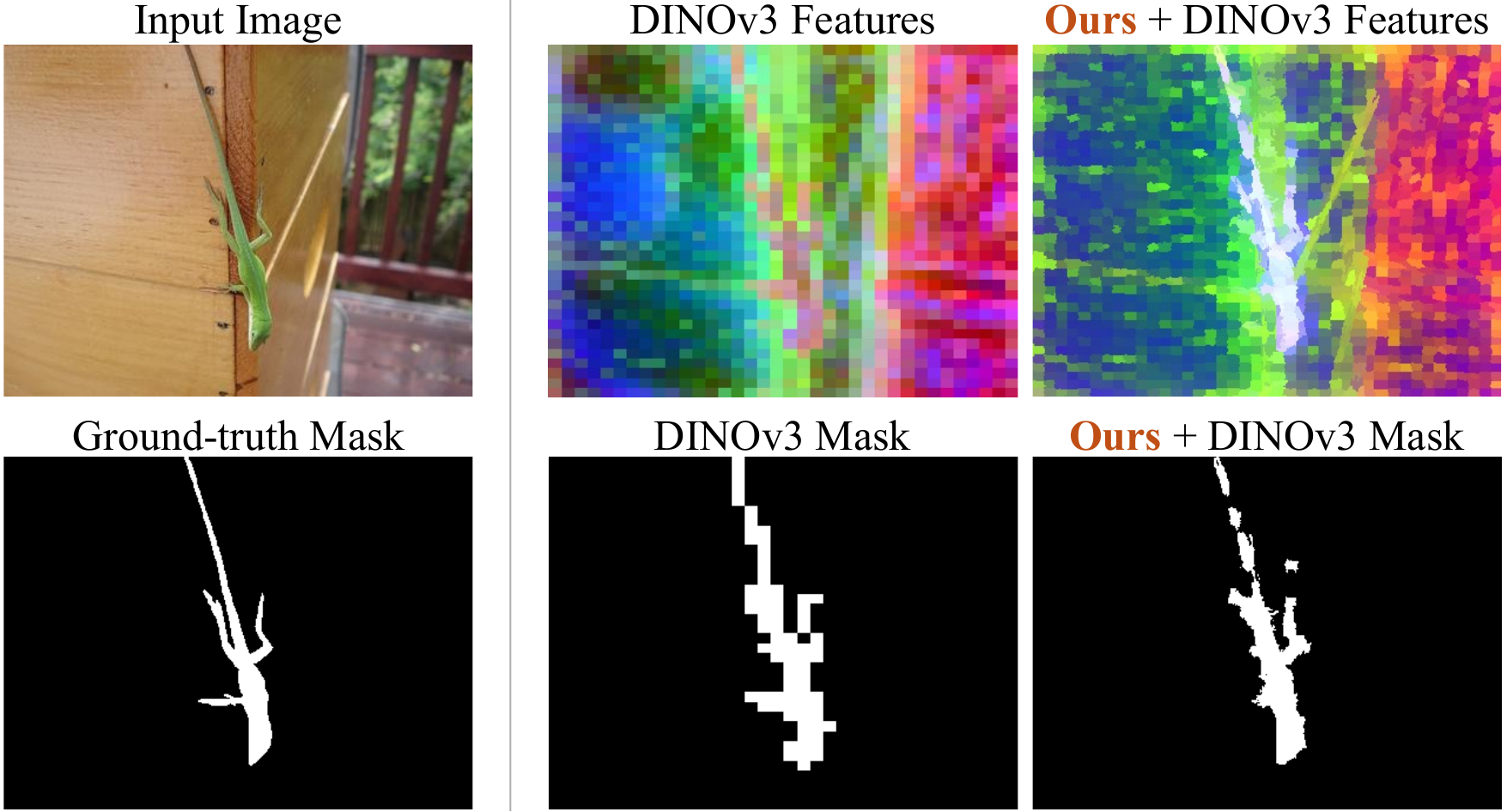}
    \vspace{-10pt}
    \caption{\textbf{Region tokens sharpen distilled DINOv3 features.}
    the DINOv3 teacher's patch features mix information from the lizard and the wall, resulting in a blocky and noisy mask; the student (ours)'s region tokens cleanly separate these, resulting in a crisp mask following the thin limbs and tail, matching ground-truth annotation.}
    \label{fig:dinov3_distill}
    \vspace{-10pt}
\end{wrapfigure}

We next check whether we can improve token-level representations and structure alignment of vision foundation models from content-adaptive spatial tokenization. We distill DINOv1~\citep{caron2021emerging}, DINOv2~\citep{oquab2023dinov2}, and DINOv3~\citep{simeoni2025dinov3} into \ours{} using images from YFCC15M dataset \cite{gu-etal-2024-rwkv}. Following the label-free alignment strategy in ~\citep{maser2026align}, the teacher remains frozen while cosine feature alignment supervises the student's global and intermediate representations (Our student uses region tokens). \rev{For DINOv2 and DINOv3, we also distill patch students with the same teacher, corpus, alignment loss, and training schedule. Equalizing the student token counts lets us measure how much gain remains after accounting for distillation on a patch grid.}. Table~\ref{tab:exp_segmentation} compares Base teachers with its corresponding distilled students through two frozen-encoder tasks that require spatial grouping or cross-image correspondence as the representative tasks for our analysis.

\textbf{Within-image Grouping (Zero-Shot Segmentation).}
TokenCut~\citep{wang2022tokencut} constructs a token-similarity graph and applies a normalized cut to discover a salient foreground object. We evaluate on ECSSD~\citep{yan2013hierarchical}, DUTS-TE~\citep{wang2017learning}, and DUT-OMRON~\citep{yang2013saliency}, \rev{using the dense evaluation setting. Table~\ref{tab:exp_segmentation} reports whole-mask IoU, maximum $F$-measure ($\beta^2=0.3$), and accuracy.} Token-level predictions are mapped to the image through their patch or region support.

\textbf{Cross-image Correspondence.}
We use INSID3~\citep{cuttano2026insid3} for \textbf{one-shot segmentation} on PASCAL-Part~\citep{chen2014detect}. Given a support image and binary annotation, INSID3 uses feature correspondence and query-image grouping to recover the indicated part. We report foreground IoU, with both teacher and student frozen and support annotation provided only at inference.

\textbf{Results.}
\rev{The patch students improve TokenCut IoU over their teachers on all three datasets. Region tokens yield a further gain in all six matched comparisons. The relative contributions vary by dataset. These show improvements in within-image grouping comes not just from the distillation but is grounded in the region tokens.} They assess the combined as well as separate effect of distillation and region representation.

One-shot transfer is more sensitive to the teacher representation. DINOv1 and DINOv2 students yield smaller foreground-IoU gains, while the DINOv3 students performs worse relative to its teacher. Among the original encoders, DINOv1 achieves the strongest TokenCut IoU, whereas DINOv3 performs best on INSID3, suggesting that spatial grouping and cross-image correspondence probe different properties of the learned representations. \rev{Our distillation objective constrains features within each image and leaves cross-image similarities unconstrained, which may account for the weaker part correspondence in the case of DINOv3 patch and region students. However, we note that \ours{}-DINOv3 still outperforms the patch student due to the presence of region tokens.}
Fig.~\ref{fig:dinov3_distill} complement these aggregate results with dense feature maps and paired segmentation examples.

\rev{\textbf{Bilateral refinement.} Applying TokenCut's bilateral solver improves every evaluated mask. For DINOv2, the refined region student leads the refined patch student on ECSSD (78.29 vs.\ 77.25 IoU), while the patch student leads on DUTS-TE (65.65 vs.\ 62.26) and DUT-OMRON (58.08 vs.\ 55.77). However, the solver adds about 40\,ms of CPU processing per image, discussed further in (Appendix~\ref{app:bilateral-refinement}).}
\begin{revisionblock}
\paragraph{Do better contours translate into better masks?}
On ECSSD we compare distilled region students with ToMe~\citep{bolya2023token} and $k$-means applied to frozen teacher patches. At 1024 tokens, the region students lead both baselines on whole-mask IoU and mask boundary F-score for all three DINO families (Appendix~\ref{app:merging-controls}). For DINOv3, the boundary F-score is 71.0 for \ours{}, 59.8 for ToMe, and 59.4 for $k$-means. The distinction between the two metrics matters at coarser budgets. At 576 tokens with DINOv1, \ours{} improves boundary F-score over $k$-means from 58.7 to 66.8 while whole-mask IoU falls from 76.5 to 75.7. Merging whole patches restricts possible mask contours to patch edges. Learning pixel-level regions allows the contour to cross a patch interior.
\end{revisionblock}

\begin{keyfindings}
    \emph{Region-token distillation improves zero-shot segmentation IoU across all comparisons, while improvements in one-shot correspondence depend on the teacher. \rev{Region tokens still make an overall positive impact, as is clear by the comparisons with patch-student.}}
\end{keyfindings}

\vspace{\vspacebeforesection}
\subsection{Token Control and Inference Cost}
\label{sec:exp_token_efficiency}
\vspace{\vspaceaftersection}
\begin{figure}
    \centering
    \includegraphics[width=\linewidth]{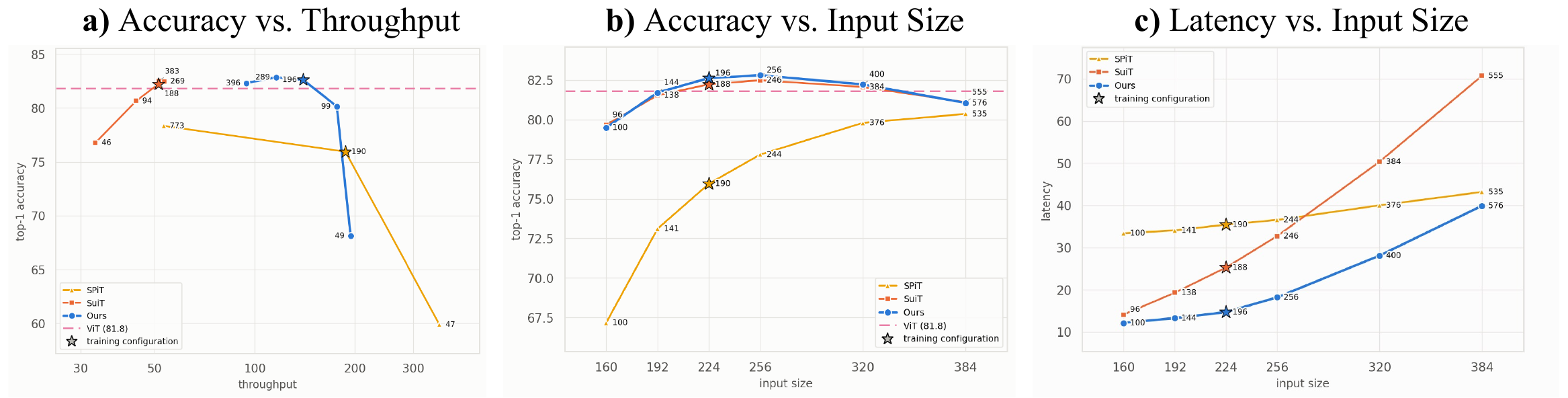}
    \caption{\textbf{Controllable tokenization lets a fixed checkpoint trade accuracy for speed, whereas scaling resolution raises cost without a matching gain.} (a) Accuracy--throughput trade-off for Base models at $224\times224$ as the token budget is varied: \ours{} retains most of its accuracy over a wide throughput range and dominates SuiT near their standard operating points, while SPiT gains throughput only at a large accuracy cost. (b, c) Accuracy and latency of the same checkpoints across input resolutions at the patch-equivalent token budget: accuracy peaks at intermediate resolutions while latency keeps rising. Labels give realized tokens per image.}
    \vspace{-10pt}
\label{fig:exp_token_efficiency}
\end{figure}


We evaluate how token count and input resolution affect the operating point of a fixed checkpoint, comparing \ours{} with SuiT and SPiT. \rev{Note that this figure shows results on the slower setting for \ours{} since SuiT and SPiT do not support the fastest setting using eager 16 and static CUDA graph since only \ours{} allows for precise token count control. For fastest latency, refer to the Table \ref{tab:exp_classification}.} Fig.~\ref{fig:exp_token_efficiency} shows that \ours{} offers a more favourable accuracy--throughput trade-off than SuiT. Reducing the token count initially improves throughput while retaining most of the classification accuracy, but aggressive reduction leads to substantial accuracy loss. SPiT achieves higher throughput at low token counts, but with substantially lower accuracy. Increasing resolution and the corresponding token budget does not consistently improve a fixed checkpoint: accuracy peaks at intermediate resolutions while inference cost continues to increase. These results highlight the value of controllable tokenization for selecting an operating point under a given computational budget.


\begin{keyfindings}
    \textit{Explicit token-count control lets a fixed checkpoint operate at different computational budgets, maintaining strong accuracy under moderate token reduction. \rev{The option of adjusting token-count additionally leads to significant speed improvements by using eager execution and static CUDA graphs in \ours}}
\end{keyfindings}

%% file: sections/experiment_tables.tex
\providecommand{\ours}{Ours}
\providecommand{\expPending}{\textemdash}
\providecommand{\expShotLabel}{PASCAL-Part}
\providecommand{\expShotDataset}{\textit{PASCAL-Part}}
\providecommand{\expImageNetS}{\textit{ImageNet-Segmentation}}

\providecommand{\ours}{ToMATOS}
\providecolor{expours}{rgb}{1,0.737,0.573}

\providecommand{\exppending}{\textemdash}
\providecommand{\expfigpanel}[3]{%
  \IfFileExists{#1}{\includegraphics[width=\linewidth]{#1}}{%
    \begingroup\setlength{\fboxsep}{8pt}%
    \fcolorbox{gray!50}{gray!4}{%
      \begin{minipage}[c][#2][c]{\dimexpr\linewidth-2\fboxsep-2\fboxrule\relax}
      \centering\small\textbf{#3}\par\medskip
      \footnotesize Figure placeholder
      \end{minipage}}%
    \endgroup}}

\newcommand{\ClfTable}{%
\begin{table*}[t]\centering\small
\setlength{\tabcolsep}{4pt}\renewcommand{\arraystretch}{1.12}
\resizebox{0.9\linewidth}{!}{%
\begin{tabular}{@{}lccccccccc@{}}\toprule
Method & Size & \multicolumn{2}{c}{\textbf{ImageNet-1K}} & \multicolumn{2}{c}{\textbf{ImageNet-ReaL}} & \multicolumn{2}{c}{\textbf{ImageNet-v2}} & \#Params (M) \\
\cmidrule(lr){3-4}\cmidrule(lr){5-6}\cmidrule(lr){7-8}
 & & top-1 $\uparrow$ & kNN $\uparrow$ & top-1 $\uparrow$ & kNN $\uparrow$ & top-1 $\uparrow$ & kNN $\uparrow$ & \\
\midrule
\textcolor{gray}{ViT / DeiT}   & \textcolor{gray}{Small} & \textcolor{gray}{79.9}             & \textcolor{gray}{77.5}           & \textcolor{gray}{83.9}             & \textcolor{gray}{84.9}           & \textcolor{gray}{68.1}             & \textcolor{gray}{57.4}           & \textcolor{gray}{22.10}      \\ 
SuiT         & Small & \underline{80.82}    & \underline{79.99}  & \underline{86.09}    & \textbf{86.33}          & \underline{69.53}    & \underline{68.30}  & 21.70      \\
SPiT         & Small & 73.25            & 70.94          & 79.22            & 78.17          & 59.21            & 78.17          & 22.20      \\
$\partial$HT & Small & 80.0             & 77.6           & 84.1             & \underline{85.9}   & 69.2             & 57.2           & 22.30      \\
 \rowcolor{gray!15} \ours{}      & Small & \textbf{81.24 }           & \textbf{80.07}          & \textbf{86.23}            & 85.52          & \textbf{70.26}            & \textbf{68.70}          & 22.10      \\ 
\midrule
\textcolor{gray}{ViT / DeiT}   & \textcolor{gray}{Base}  & \textcolor{gray}{81.8}             & \textcolor{gray}{80.4}           & \textcolor{gray}{86.7}             & \textcolor{gray}{87.3}           & \textcolor{gray}{71.1}             & \textcolor{gray}{62.1}           & \textcolor{gray}{86.80}      \\ 
SuiT         & Base  & 82.24            & 81.73          & 87.00            & \underline{87.47}  & 70.85            & 70.14          & 86.00      \\
SPiT         & Base  & 75.96            & 71.51          & 82.28            & 79.20          & 63.16            & 58.03          & 86.80      \\
$\partial$HT & Base  & \textbf{83.2}             & \textbf{80.3}           & \underline{87.4}     & \textbf{88.2}           & \textbf{72.8}             & 62.1           & 86.90      \\
\rowcolor{gray!15} \ours{}      & Base  & \underline{82.66}    & \underline{80.22}  & \textbf{87.43}    & 85.26          & \underline{71.52}    & \underline{68.95}  & 86.70       \\
\bottomrule\end{tabular}}
\caption{Supervised classification at $224\times224$. \shubham{Numbers are final. Add a symbol to  dHT for saying not reproduced results. And add a nice caption}}
\label{tab:exp_classification}\end{table*}
}

\newcommand{\SegTable}{%
\begin{table*}[t]
\centering
\small
\setlength{\tabcolsep}{4pt}
\renewcommand{\arraystretch}{1.12}
\resizebox{\linewidth}{!}{%
\begin{tabular}{lcccccccccc} 
\toprule
\textbf{Encoder}                                 & \multicolumn{9}{c}{\textbf{Zero-shot: TokenCut}}                                                                                                             & \textbf{One-shot: INSID3}  \\ 
\cmidrule(l){2-10}\cmidrule(lr){11-11}
                                                 & \multicolumn{3}{c}{ECSSD}                          & \multicolumn{3}{c}{DUTS-TE}                        & \multicolumn{3}{c}{DUT-OMRON}                      & \expShotLabel{}            \\ 
\cmidrule(l){2-10}
                                                 & IoU $\uparrow$ & $F_\max\uparrow$ & Acc $\uparrow$ & IoU $\uparrow$ & $F_\max\uparrow$ & Acc $\uparrow$ & IoU $\uparrow$ & $F_\max\uparrow$ & Acc $\uparrow$ & FG-IoU~$\uparrow$          \\ 
\midrule
\rowcolor[rgb]{0.804,0.804,0.804} ViT/DeiT       & 58.59          & {72.80}    & {83.76}  & {44.85}  & {60.91}    & {81.40}  & {35.35}  & {50.23}    & {75.22}  & 35.45                      \\
SuiT                                             & 50.36          & 59.88            & 77.56          & 29.59          & 40.03            & 74.78          & 23.88          & 31.52            & 70.30          & 29.04                      \\
SPiT                                             & \textbf{70.41} & \textbf{80.68}   & \textbf{86.42} & \textbf{53.97} & \textbf{70.21}   & \textbf{82.60} & \textbf{46.24} & \textbf{61.26}   & \textbf{78.66} & \textbf{47.01}                \\
\rowcolor[rgb]{0.753,0.816,0.753} \ours                                            & {60.28}  & 71.71            & 81.23          & 39.26          & 52.49            & 76.12          & 32.75          & 43.27            & 72.82          & 32.57                      \\ 
\hline
DINOv1                                           & 77.05          & \underline{88.37}    & \textbf{93.22} & 62.03          & \textbf{80.91}   & \textbf{91.11} & 56.14          & \underline{73.73}    & \underline{87.71}  & \underline{47.60}              \\
SuiT-DINOv1                                      & \textbf{80.26} & \textbf{89.53}   & 93.06          & 60.77          & 77.18            & 88.34          & \underline{57.00}  & 72.16            & 86.51          & 30.75                      \\
\rowcolor[rgb]{0.753,0.816,0.753} \ours{}–DINOv1 & \underline{78.66}  & 87.77            & \underline{93.10}  & \underline{63.67}  & \underline{80.48}    & \underline{91.07}  & \textbf{57.84} & \textbf{74.38}   & \textbf{88.04} & \textbf{49.19}             \\ 
\hline
DINOv2                                           & 64.55          & 78.68            & 87.04          & 51.78          & 71.75            & 86.19          & 43.80          & 62.58            & 80.86          & 50.45                      \\
\rowcolor[rgb]{0.753,0.816,0.753} \ours{}–DINOv2 & \textbf{74.84} & \textbf{86.39}   & \textbf{90.84} & \textbf{55.95} & \textbf{76.26}   & \textbf{86.57} & \textbf{49.28} & \textbf{68.37}   & \textbf{82.14} & \textbf{52.45}             \\ 
\hline
DINOv3                                           & 72.90          & 86.46            & 89.94          & 57.35          & 78.23            & 86.82          & 48.46          & 69.41            & 81.73          & \textbf{55.80}             \\
\rowcolor[rgb]{0.753,0.816,0.753} \ours{}–DINOv3 & \textbf{77.10} & \textbf{86.71}   & \textbf{91.47} & \textbf{64.58} & \textbf{82.37}   & \textbf{90.72} & \textbf{52.90} & \textbf{69.87}   & \textbf{84.62} & 52.38                      \\
\bottomrule
\end{tabular}%
}
\caption{Frozen-encoder segmentation using base-size models.
TokenCut results are evaluated on the full ECSSD (1{,}000 images),
DUTS-TE (5{,}019), and DUT-OMRON (5{,}168) datasets at input
resolution 576. All scores are reported as percentages;
$F_{\max}$ uses $\beta^2=0.3$.
INSID3 reports provisional one-shot foreground IoU on
\expShotDataset{}, using a single fold of 60 episodes.
Bold and underlined values indicate the best and second-best
TokenCut results in each column, respectively.
Missing entries indicate unavailable results.}
\label{tab:exp_segmentation}
\end{table*}
}

\newcommand{\DistillTable}{%
\begin{table*}[t]\centering\small
\setlength{\tabcolsep}{4pt}\renewcommand{\arraystretch}{1.12}
\resizebox{\linewidth}{!}{%
\begin{tabular}{@{}lccccc@{}}\toprule
\textbf{Encoder} & \textbf{Size} & \textbf{Role} & \textbf{IN-1K kNN $\uparrow$} & \textbf{CUB linear $\uparrow$} & \textbf{Flowers linear $\uparrow$} \\
\midrule
DINOv1 & S & Teacher & \expPending & \expPending & \expPending \\
\ours{} $\leftarrow$ DINOv1 & S & Student & \expPending & \expPending & \expPending \\
\midrule
DINOv2 & S & Teacher & \expPending & \expPending & \expPending \\
\ours{} $\leftarrow$ DINOv2 & S & Student & \expPending & \expPending & \expPending \\
\midrule
DINOv3 & S & Teacher & \expPending & \expPending & \expPending \\
\ours{} $\leftarrow$ DINOv3 & S & Student & \expPending & \expPending & \expPending \\
\midrule
DINOv1 & B & Teacher & \expPending & \expPending & \expPending \\
\ours{} $\leftarrow$ DINOv1 & B & Student & \expPending & \expPending & \expPending \\
\midrule
DINOv2 & B & Teacher & \expPending & \expPending & \expPending \\
\ours{} $\leftarrow$ DINOv2 & B & Student & \expPending & \expPending & \expPending \\
\midrule
DINOv3 & B & Teacher & \expPending & \expPending & \expPending \\
\ours{} $\leftarrow$ DINOv3 & B & Student & \expPending & \expPending & \expPending \\
\bottomrule\end{tabular}}
\caption{Paired frozen-feature evaluation of each DINO teacher and its region-token student. NOT YET RUN: no kNN or linear-probe experiments have been performed, so every cell is a placeholder rather than a measurement.}
\label{tab:exp_distill_transfer}\end{table*}
}

\newcommand{\InterpTable}{%
\begin{table*}[t]\centering\small
\setlength{\tabcolsep}{3pt}\renewcommand{\arraystretch}{1.12}
\resizebox{\linewidth}{!}{%
\begin{tabular}{lcccccccccccc} 
\toprule
\textbf{Model}                             & \textbf{Size} & \multicolumn{6}{c}{\textbf{Faithfulness: ImageNet-1K}}                      & \multicolumn{4}{c}{\textbf{Localization: ImageNet-S}}             & \textbf{Consistency}  \\ 
\cmidrule(l){3-12}\cmidrule(lr){13-13}
                                           &               & \multicolumn{3}{c}{Comprehensiveness} & \multicolumn{3}{c}{Sufficiency}     & EPG               & FG IoU            & Binary mIoU & Pixel acc.  & $C^2_\rm cls$         \\ 
\cmidrule(l){3-8}
                                           &               & LIME~ & LeGrad & {\cellcolor[rgb]{1,1,0.49}}$\Delta\uparrow$     & LIME  & LeGrad & {\cellcolor[rgb]{1,1,0.49}}$\Delta\downarrow$ & $\uparrow$        & $\uparrow$        & $\uparrow$  & $\uparrow$  & $\uparrow$            \\ 
\midrule
\rowcolor[rgb]{0.804,0.804,0.804} ViT/DEiT & Small         & 47.00 & 69.91  & \textbf{+22.91}      & 67.51 & 84.82  & +17.32             & 45.05             & 35.37             & 52.43       & 74.64       & \expPending           \\
SuiT                                       & Small         & 34.65 & 35.20  & +0.55                & 54.27 & 52.20  & \underline{-2.06}      & 57.88             & 54.42             & 66.84       & 84.34       & \expPending           \\
SPiT                                       & Small         & 45.29 & 46.44  & +1.15                & 68.77 & 73.46  & +4.69              & 52.10             & 48.71             & 62.64       & 81.55       & \expPending           \\
\rowcolor[rgb]{0.753,0.816,0.753} \ours{}  & Small         & 42.97 & 54.44  & \underline{+11.47}       & 74.28 & 68.77  & \textbf{-5.51}     & 58.65–\expPending & 57.82–\expPending & \expPending & \expPending & \expPending           \\ 
\midrule
\rowcolor[rgb]{0.804,0.804,0.804} ViT/DEiT & Base          & 44.81 & 55.63  & \textbf{+10.82}      & 61.34 & 70.04  & +8.70              & 46.52             & 43.18             & 56.62       & 76.26       & \expPending           \\
SuiT                                       & Base          & 33.51 & 39.13  & +5.62                & 55.74 & 49.03  & \underline{-6.72}      & 41.58             & 48.52             & 54.89       & 70.84       & \expPending           \\
SPiT                                       & Base          & 41.16 & 39.23  & -1.93                & 52.93 & 57.55  & +4.61              & 51.29             & 54.99             & 65.55       & 81.85       & \expPending           \\
\rowcolor[rgb]{0.753,0.816,0.753} \ours{}  & Base          & 40.08 & 49.66  & \underline{+9.58}        & 71.49 & 63.20  & \textbf{-8.29}     & 52.35–\expPending & 63.04–\expPending & \expPending & \expPending & \expPending           \\
\bottomrule
\end{tabular}}
\caption{Combined interpretability evaluation, all values $\times100$. Comp./Suff. use SPiT's protocol, $Q=(0.01,0.05,0.2,0.5)$, on 1{,}000 ImageNet images with mean-colour occlusion in pixel space; the LIME baseline uses independently computed SLIC superpixels shared by every model, at 128 samples per image rather than LIME's default 1{,}000. $\Delta\mathrm{Comp}=\mathrm{Comp}_{\mathrm{LeGrad}}-\mathrm{Comp}_{\mathrm{LIME}}$ and $\Delta\mathrm{Suff}=\mathrm{Suff}_{\mathrm{LIME}}-\mathrm{Suff}_{\mathrm{LeGrad}}$, so both favour LeGrad when positive. EPG and FG IoU evaluate LeGrad against \expImageNetS{} using the ground-truth class as the query; a UNIFORM attribution scores EPG $=29.66$ on this set, which is the floor these numbers should be read against. Binary mIoU, pixel accuracy and $C^2_{\rm cls}$ have not been computed.}
\label{tab:exp_interpretability}\end{table*}

}


%% file: tabs/main/classification.tex
\begin{table*}[t]
\centering\small
\setlength{\tabcolsep}{4pt}
\renewcommand{\arraystretch}{1.12}
\caption{\textbf{\ours{} maintains on-par or better accuracy as ViT models.}
Supervised classification top-1 and kNN accuracy (\%), parameter counts, and latency \rev{(fastest setting for each model)}.
$^{\dagger}$Results reported by $\partial$HT, not reproduced in our evaluation. \rev{DeiT (dist.) denotes
the distilled checkpoint.} Bold and underlining mark the best and
second-best results among adaptive tokenizers at each model size.
$^\dagger$Published $\partial$HT results. \rev{*Forward pass using only the available tokenizer code.} Dashes indicate unavailable
measurements under the stated protocol.}
\label{tab:exp_classification}

\resizebox{.8\linewidth}{!}{%
\begin{tabular}{@{}llllcccccc@{}}
\toprule
\multirow{2}{*}{Method}
  & \multirow{2}{*}{Size}
  & \multirow{2}{*}{\#Params}
  & \multirow{2}{*}{\shortstack{Latency\\(ms) $\downarrow$}}
  & \multicolumn{2}{c}{ImageNet-1K}
  & \multicolumn{2}{c}{ImageNet-ReaL}
  & \multicolumn{2}{c}{ImageNet-v2} \\
\cmidrule(lr){5-6}\cmidrule(lr){7-8}\cmidrule(l){9-10}
  & & &
  & top-1 $\uparrow$ & kNN $\uparrow$
  & top-1 $\uparrow$ & kNN $\uparrow$
  & top-1 $\uparrow$ & kNN $\uparrow$ \\
\midrule

\textcolor{gray}{ViT} & \textcolor{gray}{Small}
  & \textcolor{gray}{22.1M} & \rev{1.9}
  & \textcolor{gray}{79.90} & \textcolor{gray}{77.50}
  & \textcolor{gray}{83.90} & \textcolor{gray}{84.90}
  & \textcolor{gray}{68.10} & \textcolor{gray}{57.40} \\
\rev{DeiT (dist.)} & \rev{Small} & \rev{22.44M} & \rev{2.0}
  & \rev{81.18} & \rev{78.53}
  & \rev{86.95} & \rev{85.40}
  & \rev{70.10} & \rev{67.43} \\
SuiT & Small & 21.7M & \rev{\underline{11.5}}
  & \rev{\underline{80.83}} & \underline{79.99}
  & \underline{86.09} & \textbf{86.33}
  & \underline{69.53} & \underline{68.30} \\
SPiT & Small & 22.2M & \rev{32.7}
  & \rev{73.22} & 70.94
  & 79.22 & 78.17
  & 59.21 & 56.61 \\
$\partial$HT$^\dagger$ & Small & 22.3M & \rev{57.8*}
  & 80.00 & 77.60
  & 84.10 & \underline{85.90}
  & 69.20 & 57.20 \\
\rowcolor{rowhighlight}
\textbf{\ours{}} & Small & 22.1M & \rev{\textbf{3.6}}
  & \textbf{81.24} & \textbf{80.07}
  & \textbf{86.23} & 85.52
  & \textbf{70.26} & \textbf{68.70} \\
\midrule

\textcolor{gray}{ViT} & \textcolor{gray}{Base}
  & \textcolor{gray}{86.8M} & \rev{3.1}
  & \textcolor{gray}{81.80} & \textcolor{gray}{80.40}
  & \textcolor{gray}{86.70} & \textcolor{gray}{87.30}
  & \textcolor{gray}{71.10} & \textcolor{gray}{62.10} \\
\rev{DeiT (dist.)} & \rev{Base} & \rev{87.34M} & \rev{3.5}
  & \rev{83.30} & \rev{80.16}
  & \rev{88.21} & \rev{86.96}
  & \rev{73.06} & \rev{69.59} \\
SuiT & Base & 86.0M & \rev{\underline{12.7}}
  & 82.24 & \textbf{81.73}
  & 87.00 & \underline{87.47}
  & 70.85 & \textbf{70.14} \\
SPiT & Base & 86.8M & \rev{34.3}
  & \rev{75.92} & 71.51
  & 82.28 & 79.20
  & 63.16 & 58.03 \\
$\partial$HT$^\dagger$ & Base & 86.9M & \rev{58.3*}
  & \textbf{83.20} & \underline{80.30}
  & \underline{87.40} & \textbf{88.20}
  & \textbf{72.80} & 62.10 \\
\rowcolor{rowhighlight}
\textbf{\ours{}} & Base & 86.7M & \rev{\textbf{5.0}}
  & \underline{82.66} & 80.22
  & \textbf{87.43} & 85.26
  & \underline{71.52} & \underline{68.95} \\
\bottomrule
\end{tabular}%
}
\end{table*}

%% file: tabs/main/intepretability.tex
\begin{table*}[t]
\centering\small
\setlength{\tabcolsep}{4pt}\renewcommand{\arraystretch}{1.12}
\caption{\textbf{\ours{} shows strong attribution localization and semantic boundary alignment.}
Faithfulness: Attribution comprehensiveness and sufficiency on IN-1K val. Localization: Attribution maps against IN-Seg masks. Semantic boundaries: precision, recall, and F-score of each model's token borders against TIPSv2-AnyUp feature edges on IN-Seg images.
ViT, SuiT and SPiT tokenizers do not depend on model size, so their boundary scores are shared by the Small and Base rows; \ours{} uses each model's training compactness ($m=0.3$ Small, $m=0.7$ Base).
Scores are scaled by 100; \textbf{best} and \underline{second best} are highlighted within each group.}
\resizebox{\linewidth}{!}{%
\begin{tabular}{@{}llccccccccc}
\toprule
\multirow{2}{*}{Method} & \multirow{2}{*}{Size}
& \multicolumn{2}{c}{Faithfulness: IN-1K}
& \multicolumn{4}{c}{Localization: IN-Seg.}
& \multicolumn{3}{c}{Semantic boundaries: IN-Seg.} \\
\cmidrule(lr){3-4}\cmidrule(lr){5-8}\cmidrule(lr){9-11}
& & Comprehensive. $\uparrow$ & Sufficiency $\downarrow$ & EPG $\uparrow$ & FG IoU $\uparrow$
& Binary mIoU $\uparrow$ & Pixel Acc. $\uparrow$
& SB-P $\uparrow$ & SB-R $\uparrow$ & SB-F $\uparrow$ \\
\midrule
\textcolor{gray}{ViT}  & \textcolor{gray}{Small} & \textcolor{gray}{44.93} & \textcolor{gray}{74.31} & \textcolor{gray}{48.79} & \textcolor{gray}{44.68} & \textcolor{gray}{56.90} & \textcolor{gray}{75.28} & \textcolor{gray}{34.9} & \textcolor{gray}{59.4} & \textcolor{gray}{43.7} \\
SuiT & Small & 40.31 & \textbf{48.58} & \underline{52.04} & \textbf{48.57} & \textbf{60.93} & \underline{78.67} & \underline{43.5} & 91.7 & \underline{58.8} \\
SPiT & Small & \underline{51.25} & \underline{66.00} & 49.98 & 43.04 & 56.38 & 75.35 & 42.5 & \textbf{95.5} & 58.5 \\
\rowcolor{rowhighlight}
\textbf{\ours{}} & Small & \textbf{54.44} & 68.77 & \textbf{55.69} & \underline{46.74} & \underline{60.62} & \textbf{80.48} & \textbf{45.6} & \underline{93.2} & \textbf{61.1} \\
\midrule
\textcolor{gray}{ViT}  & \textcolor{gray}{Base} & \textcolor{gray}{39.96} & \textcolor{gray}{70.04} & \textcolor{gray}{49.13} & \textcolor{gray}{45.82} & \textcolor{gray}{56.75} & \textcolor{gray}{74.61} & \textcolor{gray}{34.9} & \textcolor{gray}{59.4} & \textcolor{gray}{43.7} \\
SuiT & Base & 39.13 & \textbf{49.03} & 43.14 & 42.84 & 53.32 & 71.52 & \underline{43.5} & \underline{91.7} & \underline{58.8} \\
SPiT & Base & \underline{46.40} & \underline{55.82} & \underline{49.51} & 44.44 & 56.14 & 74.42 & 42.5 & \textbf{95.5} & 58.5 \\
\rowcolor{rowhighlight}
\textbf{\ours{}} & Base & \textbf{49.66} & 63.20 & \textbf{51.73} & \textbf{46.86} & \textbf{60.77} & \textbf{80.73} & \textbf{45.0} & 90.3 & \textbf{59.9} \\
\bottomrule
\end{tabular}}
\vspace{-14pt}
\label{tab:exp_interpretability}
\end{table*}

%% file: tabs/main/segmentation.tex
\begin{table*}[t]
\centering\small
\setlength{\tabcolsep}{3.2pt}
\renewcommand{\arraystretch}{1.12}
\caption{\textbf{\ours{} remains competitive or improves zero-shot grouping over every DINO teacher.}
\rev{We compare frozen ViT-B teachers with their \ours{} students and patch-token student after distillation on YFCC15M. TokenCut measures within-image grouping on ECSSD, DUTS-TE, and DUT-OMRON at 576-pixel resolution and uses unrefined masks. Within each matched comparison, the teacher, patch student, and \ours{} student use 1681 tokens for DINOv2 and 1296 tokens for DINOv1 and DINOv3.
INSID3 measures one-shot correspondence on PASCAL-Part (foreground IoU across all folds).
\ours{} raises TokenCut IoU for all three teachers, with the largest gains on DINOv2 ($+10.3$ IoU on ECSSD), and improves one-shot correspondence for DINOv1 and DINOv2. \ours{} improves over the patch-student on every metric across the board.
All scores are percentages; bold marks the better result within each teacher-student grouping.}}
\label{tab:exp_segmentation}

\resizebox{\linewidth}{!}{%
\begin{tabular}{@{}l*{10}{c}@{}}
\toprule
\multirow{3}{*}{Encoder}
  & \multicolumn{9}{c}{Zero-shot grouping: TokenCut}
  & One-shot: INSID3 \\
\cmidrule(lr){2-10}\cmidrule(l){11-11}
  & \multicolumn{3}{c}{ECSSD}
  & \multicolumn{3}{c}{DUTS-TE}
  & \multicolumn{3}{c}{DUT-OMRON}
  & PASCAL-Part \\
\cmidrule(lr){2-4}\cmidrule(lr){5-7}
\cmidrule(lr){8-10}\cmidrule(l){11-11}
  & IoU $\uparrow$ & $F_{\max}\uparrow$ & Acc. $\uparrow$
  & IoU $\uparrow$ & $F_{\max}\uparrow$ & Acc. $\uparrow$
  & IoU $\uparrow$ & $F_{\max}\uparrow$ & Acc. $\uparrow$
  & FG IoU $\uparrow$ \\
\midrule

DINOv1
  & 77.05 & \textbf{88.37} & \textbf{93.22}
  & 62.03 & \textbf{80.91} & \textbf{91.11}
  & 56.14 & \rev{\textbf{73.73}} & 87.71
  & 47.60 \\
\rowcolor{rowhighlight}
\textbf{\ours{}--DINOv1}
  & \rev{\textbf{78.37}} & \rev{87.69} & \rev{93.03}
  & \rev{\textbf{63.22}} & \rev{79.95} & \rev{90.91}
  & \rev{\textbf{57.25}} & \rev{73.51} & \rev{\textbf{87.73}}
  & \textbf{49.19} \\
\midrule

\rev{DINOv2}
  & \rev{64.35} & \rev{81.04} & \rev{85.61}
  & \rev{48.41} & \rev{72.99} & \rev{83.15}
  & \rev{42.20} & \rev{64.02} & \rev{78.16}
  & \rev{52.24} \\
\rev{Patch student (DINOv2)}
  & \rev{68.69} & \rev{82.12} & \rev{88.04}
  & \rev{55.07} & \rev{75.95} & \rev{\textbf{86.93}}
  & \rev{47.89} & \rev{67.11} & \rev{\textbf{82.22}}
  & \rev{50.34} \\
\rowcolor{rowhighlight}
\textbf{\ours{}--DINOv2}
  & \rev{\textbf{74.88}} & \textbf{86.39} & \rev{\textbf{90.91}}
  & \rev{\textbf{55.97}} & \rev{\textbf{76.31}} & \rev{86.60}
  & \rev{\textbf{49.30}} & \rev{\textbf{68.46}} & \rev{82.13}
  & \textbf{52.45} \\
\midrule

DINOv3
  & 72.90 & 86.46 & 89.94
  & 57.35 & 78.23 & 86.82
  & 48.46 & 69.41 & 81.73
  & \textbf{55.80} \\
\rev{Patch student (DINOv3)}
  & \rev{73.75} & \rev{83.40} & \rev{90.98}
  & \rev{59.11} & \rev{77.14} & \rev{89.65}
  & \rev{50.05} & \rev{65.67} & \rev{\textbf{84.91}}
  & \rev{49.41} \\
\rowcolor{rowhighlight}
\textbf{\ours{}--DINOv3}
  & \rev{\textbf{76.50}} & \rev{\textbf{86.64}} & \rev{\textbf{91.26}}
  & \rev{\textbf{63.70}} & \rev{\textbf{81.55}} & \rev{\textbf{90.34}}
  & \rev{\textbf{52.40}} & \rev{\textbf{69.65}} & \rev{84.36}
  & 51.74 \\
\bottomrule
\end{tabular}%
}
\end{table*}

%% file: sections/5_conclusion.tex
\vspace{\vspacebeforesection}
\section{Conclusion}
\vspace{\vspaceaftersection}


We introduced \ours, a content-adaptive tokenizer with GPU-efficient region construction and explicit token-count control. Our tokens improve semantic alignment and attribution faithfulness while maintaining competitive classification performance with traditional patch-based ViTs and other adaptive tokenizers. DINO-family distillation consistently improves zero-shot segmentation, showing that spatially structured tokens can support strong transfer within standard vision transformers. We further discuss our limitation and future work in Appendix \cref{app:limitations} and \cref{app:future-work}.


%% file: sections/6_appendix.tex
\numberwithin{equation}{section}
\numberwithin{table}{section}
\numberwithin{figure}{section}
\providecommand{\ours}{\textsc{ToMATOS}}
\providecolor{rowhighlight}{rgb}{1,0.737,0.573}
\providecolor{rowhighlightlight}{rgb}{1,0.921,0.872}
\newif\ifappendixdraft
\appendixdrafttrue
\newcommand{\appverify}[1]{\ifappendixdraft\par\smallskip\noindent\textit{\textbf{To verify.} #1}\par\smallskip\fi}
\newcommand{\appmissing}{\textemdash}
\newcommand{\appfigure}[4]{%
  \begin{figure}[tb]
  \centering
  \IfFileExists{#1}{\includegraphics[width=\linewidth]{#1}}{%
    \fbox{\parbox[c][0.15\textheight][c]{0.93\linewidth}{%
      \centering\textbf{Figure to insert}\par\medskip #2}}}
  \caption{#3}\label{#4}
  \end{figure}}
\input{sections/appendix_tables}


\providecommand{\appendixpapertitle}{%
  \ours{}: Tokens Meaningfully Aligned to Object Semantics
}

\begin{center}
  {\LARGE\bfseries \appendixpapertitle\par}
  \vspace{1em}
  {\Large\bfseries Appendix\par}
\end{center}
\vspace{0.5em}
\noindent
This supplement provides additional method and implementation details, training settings, evaluation protocols, and qualitative comparisons for \ours{}. We further examine semantic-boundary alignment across token budgets and reference representations, the contribution of teacher features on region supports, and one-shot segmentation performance across folds.
\par\vspace{1em}

\begingroup
\makeatletter
\c@tocdepth=2\relax
\renewcommand{\@dotsep}{4.5}
\renewcommand{\@pnumwidth}{2em}
\renewcommand{\@tocrmarg}{3em}
\newcommand{\appcontentssection}[2]{%
  \par\addvspace{0.5em}%
  {\bfseries\@dottedtocline{1}{0em}{2.8em}%
    {\numberline{(\ref{#1})}#2}{\textbf{\pageref{#1}}}}}
\newcommand{\appcontentssubsection}[2]{%
  \@dottedtocline{2}{2.8em}{3.5em}%
    {\numberline{(\ref{#1})}#2}{\pageref{#1}}}
\appcontentssection{app:method}{Method and Implementation Details}
\appcontentssubsection{app:architecture}{Architecture}
\appcontentssubsection{app:flash-snic}{Flash-SNIC Region Construction}
\appcontentssubsection{app:soft-assignments}{Rolling PCA and Sparse Soft Assignments}
\appcontentssubsection{app:pooling}{Region Pooling Variants}
\appcontentssubsection{app:map-back}{Mapping Token Features to Pixels}
\appcontentssection{app:training}{Training Details}
\appcontentssubsection{app:classification-training}{ImageNet-1K Classification}
\appcontentssubsection{app:distillation}{Distillation from DINO Teachers}
\appcontentssection{app:evaluation}{Evaluation Protocols}
\appcontentssubsection{app:classification-eval}{Classification}
\appcontentssubsection{app:attribution}{Attribution Faithfulness and Localization}
\appcontentssubsection{app:semantic-boundary-alignment}{Semantic-Boundary Alignment}
\appcontentssubsection{app:tokencut}{TokenCut}
\appcontentssubsection{app:insid3}{INSID3}
\appcontentssubsection{app:datasets}{Datasets}
\appcontentssection{app:results}{Additional Quantitative Results}
\appcontentssubsection{app:boundary-results}{Semantic-Boundary Alignment across Budgets and References}
\appcontentssubsection{app:runtime-controls}{\rev{Inference Paths and Throughput}}

\appcontentssubsection{app:original-dense}{\rev{Detailed Dense Evaluation}}

\appcontentssubsection{app:bilateral-refinement}{\rev{Bilateral Refinement of TokenCut Masks}}

\appcontentssubsection{app:merging-controls}{\rev{Merging and Clustering Frozen Patches}}

\appcontentssubsection{app:budget-sensitivity}{\rev{Inference Sensitivity}}

\appcontentssubsection{app:teacher-on-regions}{Teacher Features on Region Supports}
\appcontentssubsection{app:insid3-results}{One-Shot Segmentation by Fold}
\appcontentssection{app:qualitative}{Additional Qualitative Comparisons}
\appcontentssection{app:limitations}{Limitations}
\appcontentssection{app:future-work}{Future Work}
\makeatother
\endgroup
\clearpage

\section{Method and Implementation Details}
\label{app:method}

\subsection{Architecture}
\label{app:architecture}
Table~\ref{tab:app-architecture} summarizes the classification models and distilled students. The tokenizer uses a full-resolution convolutional feature extractor, a low-dimensional clustering projection, and a separate feature stream for token construction. Classification models use mean--max pooling, whereas distilled students use learnable box pooling. These variants share the region-construction procedure but provide different paths from the training objective to the tokenizer.

The classification backbones contain a class token and a distillation token. Distilled Base students instead use a class token and four register tokens, together with query/key normalization and two-dimensional rotary positional embeddings evaluated at region centroids. The rotary temperature is $100$. Fourier positional features use scale $\sigma=10$ and are incorporated before region pooling.

\subsection{Flash-SNIC Region Construction}
\label{app:flash-snic}
Given an $H\times W$ image, a requested token budget $K$, compactness $m$, and propagation budget $T$, seeds are distributed on an aspect-ratio-aware lattice. The nominal spacing is $S=\max(1,\lfloor\sqrt{HW/K}\rfloor)$. For pixel features $\mathbf f_i$ and positions $\mathbf p_i$, the seed-based assignment cost used in the main formulation is
\begin{equation}
d(i,k)=\|\mathbf f_i-\mathbf f_{s_k}\|_2^2+
\frac{m^2}{S^2}\|\mathbf p_i-\mathbf p_{s_k}\|_2^2.
\label{eq:app-assignment-cost}
\end{equation}
Only seeds are initially labeled. At each sweep, every pixel considers the valid labels at its own position and its four-connected neighbours. Updates are synchronous: every new label is computed from the preceding sweep. A labeled pixel changes its label only when the cost decreases, preserving its current label on ties. An unlabeled pixel remains unlabeled if no valid candidate is available. After $T$ sweeps, remaining unlabeled pixels are assigned to the spatially nearest seed.

\AppArchitectureTable

\paragraph{Parallel procedure.}
For each image, the computation is:
\begin{enumerate}
\item Construct the seed lattice and initialize $\ell_i^{(0)}$ to its seed label, or to an unassigned sentinel elsewhere.
\item For $t=0,\ldots,T-1$, collect valid candidate labels $\mathcal C_i^{(t)}$ from pixel $i$ and its four neighbours, and compute
\[
\ell_i^{(t+1)}\in\arg\min_{k\in\mathcal C_i^{(t)}}d(i,k)
\]
in parallel, with the empty-set and tie rules above.
\item Attach remaining unlabeled pixels to their nearest seed in position space.
\item Collect the nine candidate slots $I_{i,1},\ldots,I_{i,9}$ from the resulting $3\times3$ label neighbourhood, retaining repeated labels and replicating labels at image borders.
\end{enumerate}
The propagation sweeps are implemented in Triton over the batch. We use $T=60$ for classification and $T=45$ for distilled students. This fixes the number of propagation steps rather than testing for convergence; it does not imply identical end-to-end runtime for every image or configuration.

The requested budget controls the seed lattice, while its integer dimensions and subsequent region construction determine the realized number of tokens. We therefore distinguish requested budgets from realized counts in our reports.

\rev{An unassigned pixel accepts a labelled four-neighbour, and an assigned pixel remains labelled. Thus the maximum Manhattan distance to the nearest lattice seed bounds the number of sweeps needed for coverage. At 224 pixels ($K=196$) and 576 pixels ($K=1681$), all pixels were assigned after 16 and 14 sweeps, respectively. Our budgets of 60 and 45 sweeps allowed further refinement; the spatial fallback was never invoked.}

\rev{At 224 pixels and $K=196$, mean region area is 256 pixels (10th--90th percentiles 130--375, coefficient of variation 0.38). The median bounding-box aspect ratio, longer side divided by shorter side, is 1.28 (1.04--2.10). At the dense operating point, the corresponding mean area is about 197 pixels, the coefficient of variation is 0.33, and median aspect ratio is 1.17. These ratios summarize box extent.}

\subsection{Rolling PCA and Sparse Soft Assignments}
\label{app:soft-assignments}
The clustering projection is a rolling PCA map to $C'=6$ channels. Its weights are refreshed every $500$ training steps using the leading six eigenvectors of a running feature covariance, with exponential-moving-average momentum $0.95$. The running mean is absorbed into the projection bias. The PCA projection is implemented as a linear layer, whose weights can optionally be updated by the optimizer between PCA refreshes. Gradients can pass through the projection to the convolutional feature extractor whenever the loss depends on the soft assignments.

For candidate distances $D_{i,s}=d(i,I_{i,s})$, the local association probabilities are
\begin{equation}
Q_{i,s}=\frac{\exp(-D_{i,s}/\tau)}{\sum_{r=1}^{9}\exp(-D_{i,r}/\tau)},
\qquad
A_{k,i}=\sum_{s=1}^{9}Q_{i,s}\mathbf 1[I_{i,s}=k].
\label{eq:app-soft-assignments}
\end{equation}
Candidate indices are treated as fixed during differentiation. Because labels may occur in several slots, their probabilities are summed to obtain the region association. Selecting the largest slot probability is therefore different from selecting the largest aggregated region probability. The hard labeling used in the supplied implementation notes is
\begin{equation}
L_i=I_{i,s_i^\star},\qquad s_i^\star=\arg\max_s Q_{i,s}.
\label{eq:app-hard-labels}
\end{equation}

For classifier pooling, the recorded temperature is $\tau=0.1$. The implementation retains the six largest candidate-slot weights and renormalizes them before aggregation. If $\mathcal S_i$ contains these six slots, the retained weights and associations are
\begin{equation}
\widetilde Q_{i,s}=
\frac{Q_{i,s}\mathbf 1[s\in\mathcal S_i]}{\sum_{r\in\mathcal S_i}Q_{i,r}},
\qquad
\widetilde A_{k,i}=\sum_s\widetilde Q_{i,s}\mathbf 1[I_{i,s}=k].
\label{eq:app-truncated-assignment}
\end{equation}
Selection of the retained slots is discrete; gradients propagate through their values. Truncation reduces aggregation work, but equality with nine-slot pooling is not a general mathematical guarantee.

\rev{A local $3\times3$ candidate window contains competing labels at 41.5\% of pixels at 224 pixels and 42.9\% at the dense operating point. This is the band in which the association weights can redistribute mass between regions. Interior features contribute to pooled token content. At $K=196$, hardening the soft assignment changes approximately 0.18\% of pixel labels relative to the propagated partition.}

\subsection{Region Pooling Variants}
\label{app:pooling}
\paragraph{Classification: mean--max pooling.}
Let $\mathbf v_i\in\mathbb R^{D/2}$ denote a pixel's projected feature with positional encoding. The classification token concatenates a soft weighted mean and a hard-region channel-wise maximum:
\begin{equation}
\boldsymbol\mu_k=
\frac{\sum_i\widetilde A_{k,i}\mathbf v_i}{\sum_i\widetilde A_{k,i}},
\qquad
\boldsymbol\nu_k=\max_{i:L_i=k}\mathbf v_i,
\qquad
\mathbf t_k=[\boldsymbol\mu_k\Vert\boldsymbol\nu_k]\in\mathbb R^D.
\label{eq:app-mean-max}
\end{equation}
The mean branch propagates gradients through both feature values and association weights; the maximum branch propagates gradients through selected feature values. The classification objective can therefore influence the clustering features through the soft mean branch.

\paragraph{Distillation: learnable box pooling.}
Distilled students use the bounding-box pooling construction in the main paper, adapted from differentiable hierarchical tokenization~\citep{aasan2025dht}. Each region's tight bounding box is resampled onto an $8\times8$ lattice. The recorded inputs comprise a 48-channel projection of dense features, RGB values, and a region occupancy mask. A learned background prototype controls the contribution of content outside the region. A normalized histogram of absolute region position and box geometry are appended, and a linear projection produces a $D$-dimensional token.

Hard memberships and box coordinates are fixed during differentiation in the stated box-pooling formulation. Gradients through sampled features still train the shared feature extractor, whose changing statistics also affect subsequent PCA refreshes. A gradient through the soft region weights requires an explicit use of those weights in pooling or a loss; box pooling with fixed hard masks alone does not provide that path.

\subsection{Mapping Token Features to Pixels}
\label{app:map-back}
For output tokens $\mathbf Z\in\mathbb R^{K_{\mathrm{out}}\times D}$, hard and soft map-back are
\begin{equation}
\mathbf u_i^{\mathrm{hard}}=\mathbf z_{L_i},
\qquad
\mathbf U^{\mathrm{soft}}=A^\top\mathbf Z.
\label{eq:app-map-back}
\end{equation}
Attribution maps, TokenCut masks, and the region visualizations use hard map-back. For INSID3, the DINOv1- and DINOv3-derived students use hard map-back, while the DINOv2-derived student uses soft map-back. When every candidate slot identifies the same region, the corresponding column of $A$ is one-hot and the two mappings coincide.

For uncertainty visualization, we use entropy over aggregated region probabilities,
\begin{equation}
H_i=-\sum_k A_{k,i}\log A_{k,i},
\label{eq:app-region-entropy}
\end{equation}
with $0\log0=0$. This entropy vanishes when all candidates identify one region. Slot entropy over $Q_{i,s}$ does not have this property, because repeated copies of the same region can share probability mass.
\appfigure{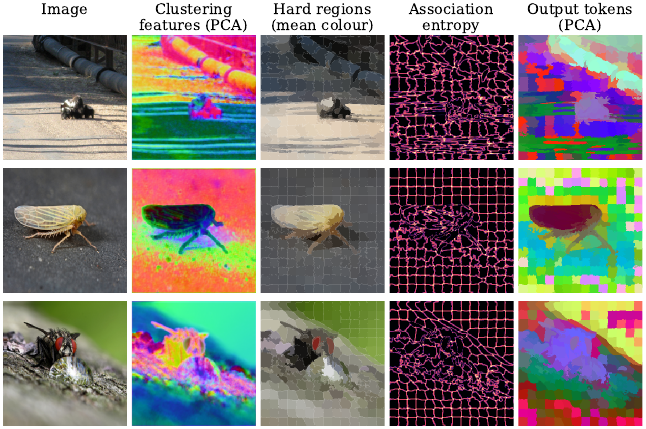}{Clustering-feature PCA; hard regions; region-association entropy; mapped output features.}{Intermediate representations of \ours. Panels show the clustering features, hard partition, entropy of the aggregated region associations, and output token features mapped to pixels. PCA colours visualize feature variation and do not denote semantic class labels.}{fig:app-pipeline}

\section{Training Details}
\label{app:training}
\subsection{ImageNet-1K Classification}
\label{app:classification-training}
Table~\ref{tab:app-classification-training} summarizes the checkpoint settings. Small and Base models use $224\times224$ inputs and a nominal training budget of $196$ tokens, with compactness $0.3$ and $0.7$, respectively. Small is trained for $100$ epochs and Base for $300$, each with five warm-up epochs. Both use hard-label distillation from RegNetY-16GF with weight $\alpha=0.5$ and a distillation token.
\AppClassificationTrainingTable

\rev{The teacher checkpoint is \texttt{regnety\_160.sw\_in12k\_ft\_in1k}. Our patch controls use the same teacher, augmentation and schedule as the region classifiers. The plain ViT reference and released DeiT checkpoints are reported separately.}

\subsection{Distillation from DINO Teachers}
\label{app:distillation}
We adapt label-free feature alignment to region-token students, following the global and intermediate alignment strategy of ALOE~\citep{maser2026align}. Teachers remain frozen. The recorded objective combines global alignment, intermediate region alignment, a transformer weight-norm penalty, and a student variance term:
\begin{align}
\mathcal L={}&\lambda_g\left(1-\cos(\mathbf z_S^{\mathrm{cls}},\mathbf z_T^{\mathrm{cls}})\right)
\nonumber\\
&+\lambda_l\sum_{t\in\mathcal T}w_t
\frac{1}{|\mathcal K|}\sum_{k\in\mathcal K}
\left(1-\cos(\widehat{\mathbf z}_{S,k}^{(t)},\widehat{\mathbf z}_{T,k}^{(t)})\right)
\nonumber\\
&+\alpha\sum_{(\mathbf W_S,\mathbf W_T)\in\mathcal W}
\left(\|\mathbf W_T\|_F-\|\mathbf W_S\|_F\right)^2
+\lambda_v\mathcal L_{\mathrm{var}}.
\label{eq:app-distillation}
\end{align}
Here $\mathcal K$ contains valid, nonempty regions, $\mathcal T=\{4,8,12\}$, $w=(0.25,1.0,1.75)$, and $\lambda_g=\lambda_l=1$. The weight-norm coefficient is $\alpha=8\times10^{-7}$ over $48$ corresponding transformer weight matrices. The variance coefficient is $\lambda_v=0.05$.

\paragraph{Patch-to-region targets.}
Let $P_p$ denote the support of teacher patch $p$, and define overlap counts $C_{k,p}=|R_k\cap P_p|$. The teacher target for region $k$ at tap $t$ is
\begin{equation}
\mathbf y_{T,k}^{(t)}=
\frac{\sum_p C_{k,p}\mathbf h_{T,p}^{(t)}}{\sum_p C_{k,p}}.
\label{eq:app-teacher-target}
\end{equation}
We use $C$ for patch-overlap counts to distinguish them from pixel-to-region probabilities $A$. This operation pools piecewise-constant patch features using their spatial overlap. It is not mathematically identical to bilinear interpolation followed by pooling. The implementation notes report cosine agreement of approximately $0.999$ in a diagnostic comparison, with $0.2$ versus $8$ ms per image; these are diagnostic measurements rather than a universal equivalence or an end-to-end runtime comparison.

Before intermediate cosine alignment, student predictions and teacher targets are divided by the same per-dimension running target scale, with momentum $0.99$ and numerical stabilizer $10^{-4}$. This is diagonal rescaling rather than full covariance whitening. It increases the relative contribution of low-variance target directions. Empty regions are excluded. Students initialize from the supervised \ours-Base model, with newly introduced components requiring their own initialization; even the DINOv1 student contains four register tokens.

\paragraph{Multi-scale curriculum.}
Stages begin at epochs $0$, $5$, $11$, $18$, and $26$. Each stage determines image resolution, region budget, and a compactness interval sampled uniformly per batch. Table~\ref{tab:app-curriculum} gives the recorded schedule. DINOv2 uses resolutions aligned with its patch size of $14$. The soft-assignment temperature increases from $0.05$ in the first stage to $0.30$ in the final stage.
\AppCurriculumTable

\paragraph{Run configurations.}
Table~\ref{tab:app-distillation-runs} lists teacher identifiers and run settings. The students use YFCC15M dataset.
\AppDistillationRunsTable

\section{Evaluation Protocols}
\label{app:evaluation}
\subsection{Classification}
\label{app:classification-eval}
We report top-1 accuracy on the full 50,000-image ImageNet-1K validation set, its ReaL relabeling, and the 10,000-image matched-frequency ImageNet-v2 split. Images are resized by the shorter side and center-cropped with crop ratio $0.875$. Weighted cosine kNN uses $k=20$, temperature $0.07$, and pre-classifier embeddings. Its reference bank contains $100$ training images per class, for $100,000$ images in total.

\subsection{Attribution Faithfulness and Localization}
\label{app:attribution}
\paragraph{Attribution maps.}
LeGrad aggregates relevance from a selected start block to the final block. Attribution maps are min-max normalized per image. Region models map token relevance through hard region labels, while patch models use their patch support.

\paragraph{Perturbation scores.}
For an image $x$, let $c=\arg\max_j p_j(x)$ be the unperturbed predicted class and let $M_q$ retain high-attribution pixels at nominal fraction $q$. Comprehensiveness and sufficiency are
\begin{align}
\operatorname{Comp}(x,q)&=p_c(x)-p_c(x_{\mathrm{remove}(M_q)}),\\
\operatorname{Suff}(x,q)&=p_c(x)-p_c(x_{\mathrm{keep}(M_q)}).
\label{eq:app-faithfulness}
\end{align}
The explained class remains fixed after perturbation. We average over $q\in\{0.01,0.05,0.2,0.5\}$ and images. Occluded pixels are replaced by the ImageNet mean colour, with the same resized image supplied to each model.

The mask threshold is the per-image $(1-q)$ attribution quantile, including ties. Thus, equal nominal fractions do not imply equal realized perturbed areas. Piecewise-constant token maps can add entire tied regions at once.

\paragraph{Localization.}
We use the 4,276-image ImageNet-Segmentation evaluation described by Guillaumin et al. and used in transformer attribution work (LeGrad). Images are resized directly to $224\times224$; masks use nearest-neighbour interpolation. The predicted class is explained, and the map is binarized at its own mean. EPG is the fraction of attribution energy inside the annotated foreground. Foreground IoU and binary mIoU are calculated from dataset-accumulated foreground/background counts, with binary mIoU averaging the two classes. Pixel accuracy measures the fraction of correctly classified pixels.

\subsection{Semantic-Boundary Alignment}
\label{app:semantic-boundary-alignment}
We evaluate the spatial partition directly, independently of classifier predictions and attribution maps. All $4,276$ ImageNet-Segmentation images are used. The main reference is TIPSv2-L/14 with AnyUp; additional references use DINOv3-L/16 and DINOv2-L/14 with registers, each with AnyUp or bilinear upsampling~\citep{cao2026tipsv2,wimmer2026anyup}. TIPSv2-L/14 and DINOv2-L/14 receive $448\times448$ inputs, while DINOv3-L/16 receives $512\times512$ inputs. All references initially produce $32\times32$ last-layer patch grids. These are upsampled to the common evaluation resolution, $224\times224$ or $384\times384$, and then $\ell_2$-normalized per pixel.

\paragraph{Reference feature edges.}
Let $\Omega$ denote the evaluation grid and $\mathbf f(p)$ its normalized reference feature. We define local feature variation and the reference edge set as
\begin{align}
e(p)&=\max_{q\in\mathcal N_4(p)}\left(1-\mathbf f(p)^\top\mathbf f(q)\right),\\
E&=\left\{p\in\Omega:e(p)\geq
\operatorname{Quantile}_{0.9}\bigl(\{e(q):q\in\Omega\}\bigr)\right\}.
\label{eq:app-semantic-edge}
\end{align}
Here $\mathcal N_4(p)$ contains valid four-connected neighbours. The threshold is computed per image; ties at the threshold are included, so the set need not contain exactly $10\%$ of the pixels.

\paragraph{Token boundaries and tolerance.}
For a hard labeling $L$, let
\begin{equation}
B=\{p\in\Omega:\exists q\in\mathcal N_4(p)\text{ with }L(p)\neq L(q)\}.
\label{eq:app-token-boundary}
\end{equation}
For a pixel set $X$, define its Chebyshev dilation by
\begin{equation}
X^{(r)}=\left\{p\in\Omega:\min_{q\in X}\|p-q\|_\infty\leq r\right\}.
\label{eq:app-boundary-dilation}
\end{equation}
We use $r=2$ pixels on the evaluation grid at both resolutions. Precision, recall, and F-score are
\begin{equation}
\mathrm{SB\text{-}P}=\frac{|B\cap E^{(r)}|}{|B|},\qquad
\mathrm{SB\text{-}R}=\frac{|E\cap B^{(r)}|}{|E|},\qquad
\mathrm{SB\text{-}F}=\frac{2\,\mathrm{SB\text{-}P}\,\mathrm{SB\text{-}R}}
{\mathrm{SB\text{-}P}+\mathrm{SB\text{-}R}}.
\label{eq:app-boundary-metrics}
\end{equation}
Precision measures how many token-border pixels lie near a feature edge; recall measures coverage of reference-edge pixels. Each score is calculated per image and then averaged, so the reported F-score is not computed from the dataset-average precision and recall. The supplied results report image-level standard errors no larger than $0.003$ on the $[0,1]$ scale. Appendix boundary tables retain this scale; multiply by $100$ to compare with the main table.

\paragraph{Tokenizer settings.}
Main-paper comparisons use each \ours{} model's training compactness. The appendix comparisons use $m=0.3$ throughout. SuiT uses half-resolution SLIC with compactness $10$, followed by nearest-neighbour label upsampling. SPiT uses an available merge level within $30\%$ of the nominal token budget; missing settings are left blank. The patch reference uses a $g\times g$ grid with $g=\operatorname{round}(\sqrt K)$. These rules produce approximately, rather than exactly, matched token counts.

\paragraph{Interpretation.}
SB-F measures agreement with the selected feature reference, not with human-annotated semantic boundaries. Its value depends on the encoder, upsampler, threshold, tolerance, and token granularity. Image-guided upsampling also contributes spatial information to the reference. The metric therefore complements object-mask and attribution evaluations; it does not establish complete-object semantics or attribution faithfulness by itself.

\subsection{TokenCut}
\label{app:tokencut}
TokenCut builds a similarity graph from a selected query, key, or value projection at a transformer block~\citep{wang2022tokencut}. Edge weights are $1$ above the selected cosine threshold $\tau_{\mathrm{TC}}$ and $10^{-5}$ otherwise. The foreground partition is obtained from the second eigenvector of the normalized graph Laplacian. Predictions are mapped through patch or region support to the annotation resolution. \rev{We report unrefined masks in the main comparison and evaluate bilateral refinement separately, thresholding the solver output at 0.5. We select the block, feature and threshold on the first 300 ECSSD images. DUTS-TE and DUT-OMRON are excluded from selection.} Table~\ref{tab:app-tokencut-settings} lists the settings for the DINO teachers and their corresponding students.
\AppTokenCutSettingsTable

\subsection{INSID3}
\label{app:insid3}
We evaluate one-shot part segmentation with INSID3 on four PASCAL-Part folds, each containing $959$ episodes with one annotated support image~\citep{cuttano2026insid3}. Encoders remain frozen. Region encoders map their tokens to pixels and average them onto the regular grid expected by the downstream procedure; at $512$ pixels the target patch-16 grid is $32\times32$. The selected configuration is reported in Table~\ref{tab:app-insid3-settings}.
\rev{Evaluation settings are selected using 150 episodes from fold 0. Folds 1--3 are held out from selection.}
\AppInsidSettingsTable

\subsection{Datasets}
\label{app:datasets}
Table~\ref{tab:app-datasets} lists the datasets and evaluation sizes. Distillation uses unlabeled YFCC images, with the exact subset depending on the run. The annotation source used for localization and boundary evaluation is ImageNet-Segmentation.
\AppDatasetsTable

\section{Additional Quantitative Results}
\label{app:results}
\subsection{Semantic-Boundary Alignment across Budgets and References}
\label{app:boundary-results}
Table~\ref{tab:app-boundary} reports semantic-boundary precision, recall, and F-score using TIPSv2-L/14 features upsampled with AnyUp. At $m=0.3$, \ours{} achieves the highest SB-F at every listed token budget at both resolutions. Its precision is also highest throughout, while recall is competitive with the other adaptive tokenizers. This consistent advantage across token granularities supports the ability of \ours{} to align region boundaries with coherent structures in the reference representation.
\AppBoundaryTable

Table~\ref{tab:app-boundary-robustness} tests whether this advantage depends on the reference encoder and upsampler. \ours{} achieves the highest SB-F in all six AnyUp comparisons and nine of the twelve displayed settings overall. SPiT leads in the remaining three bilinear comparisons. The agreement across the three AnyUp reference encoders supports the consistency of the boundary alignment, while the bilinear results show that the construction of the feature reference also affects the ranking.
\AppBoundaryRobustnessTable

\subsection{\rev{Inference Paths and Throughput}}
\label{app:runtime-controls}
\rev{The fastest path for DeiT and \ours{} uses CUDA-graph capture and FP16 autocast. Clustering in \ours{} remains in FP32. The fixed realized token count permits static tensor shapes and batched pooling. Top-1 remains 81.24/82.66 for Small/Base. SuiT uses CPU tokenization; the tested SPiT and $\partial$HT implementations have data-dependent counts. Their fastest measured batch-one timings are the eager timings.}
\AppInferenceControls

\subsection{\rev{Detailed Dense Evaluation}}
\label{app:original-dense}
\rev{Table~\ref{tab:app-matched-token} isolates the additional gain of region tokens at equal student token counts. Table~\ref{tab:exp_segmentation} gives the full metrics at the original operating points.}
\AppMatchedTokenTable

\subsection{\rev{Bilateral Refinement of TokenCut Masks}}
\label{app:bilateral-refinement}
\rev{Refinement improves every evaluated mask and adds about 40\,ms of CPU processing per image. For DINOv2, the refined patch student leads on DUTS-TE and DUT-OMRON, and the region student leads on ECSSD. Results summarised in Table \ref{tab:app-bilateral}}
\AppBilateralTable

\subsection{\rev{Merging and Clustering Frozen Patches}}
\label{app:merging-controls}
\rev{We apply ToMe~\citep{bolya2023token} and $k$-means to frozen DINO teacher patches. Clustering uses features and positions. The region encoders are distilled students. The region predictions yield the highest boundary F-score in all six reduced-budget comparisons. DINOv1 at 576 tokens is the exception on whole-mask IoU.}
\AppMergingTable

\subsection{\rev{Inference Sensitivity}}
\label{app:budget-sensitivity}
\rev{At 224 pixels, varying compactness from 0.1 to 2.0 changes top-1 by less than 0.7 points for both sizes. At $K=196$, 0.067\% of pixel labels differ between 60 sweeps and a fourfold larger sweep budget. At $K=49$, disagreement rises to 3.15\%.}
\AppBudgetSweep

\subsection{Teacher Features on Region Supports}
\label{app:teacher-on-regions}
To examine the contribution of spatial support without retraining the encoder, we pool frozen teacher features onto regions generated by the corresponding distilled student's tokenizer. Pooling uses patch--region overlap as in Eq.~\eqref{eq:app-teacher-target}. The teacher's block, feature type, and TokenCut threshold remain those of its patch-token baseline. The experiment uses ECSSD at $576$ pixels, or $574$ for DINOv2.

Table~\ref{tab:app-teacher-regions} shows that the distilled students outperform both their patch teachers and all corresponding teacher-on-region configurations. At requested $K=1693$, region pooling alone improves teacher IoU by $1.22$, $4.53$, and $0.04$ points for DINOv1, DINOv2, and DINOv3, respectively. The corresponding students improve on the patch teachers by $1.61$, $10.29$, and $4.20$ points. These results suggest that region support contributes to the observed improvement, while the learned student representations provide benefits beyond pooling the original teacher features onto regions.

The effect of region support depends on granularity: at $K=576$, pooling reduces IoU for all three teachers. Moreover, the student rows use their own TokenCut settings, and the regions are produced by trained student tokenizers. This comparison therefore probes the contribution of region support without fully isolating it from representation learning and downstream configuration.
\AppTeacherRegionsTable

\subsection{One-Shot Segmentation by Fold}
\label{app:insid3-results}
\rev{Table~\ref{tab:app-insid3-folds} gives fold-wise results under the original settings. Its DINOv2 reference without registers scores 50.45. The register-equipped teacher used for distillation scores 52.24 (Table~\ref{tab:app-insid3-controls}). The DINOv3 teacher scores 55.80, compared with 51.74 for the region student.}
\AppInsidFoldsTable
\AppInsidControls

\section{Additional Qualitative Comparisons}
\label{app:qualitative}
The qualitative comparisons complement the boundary and segmentation results by showing region geometry, attribution maps, and dense predictions on individual images. Attribution comparisons are shown separately for the Small and Base models; the tokenizer figures use \ours{}-S, and the teacher--student comparisons use the Base encoders reported in the main paper. Examples were selected among images on which \ours{} or the distilled student compares favourably with the other models, as stated for each figure; they illustrate qualitative differences and are not a representative sample. Aggregate results are reported in Appendix~\ref{app:results} and the main paper.

\paragraph{Region alignment.}
Figure~\ref{fig:app-boundary-gallery} compares adaptive tokenizations and a regular patch grid against the same reference-feature edges on four ImageNet-Segmentation images at $224\times224$ pixels, with the \ours{}-S tokenizer at its training compactness $m=0.3$ and $K=196$. The overlays show where token borders follow reference edges, where they introduce additional borders, and which reference edges remain uncovered. The images were chosen where \ours{} obtains a higher per-image SB-F than SuiT and SPiT.
\appfigure{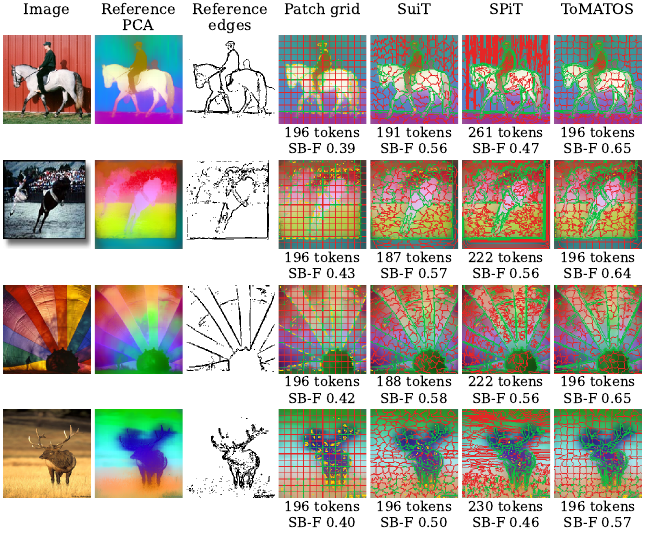}{Four images: RGB, reference PCA, reference edges, and token borders for the patch grid, SuiT, SPiT, and \ours{}-S.}{Token borders compared with TIPSv2-L/14--AnyUp feature edges at approximately 196 tokens (\ours{}-S, $m=0.3$). Green denotes a token border within two pixels of a reference edge, red a border away from every reference edge, and yellow a reference edge without a nearby token border. Realized token counts and per-image SB-F are given below each panel.}{fig:app-boundary-gallery}

\paragraph{Compactness and token budget.}
Compactness controls the relative contribution of spatial distance in Eq.~\eqref{eq:app-assignment-cost}, and the requested token count sets the seed lattice. Using the \ours{}-S tokenizer, Figure~\ref{fig:app-compactness} varies $m\in\{0.2,0.5,1.0,1.5\}$ at a fixed budget of $K=81$ tokens, and Figure~\ref{fig:app-token-count} varies $K\in\{32,64,81,128\}$ at fixed $m=0.5$. Both figures use the same four images at $224\times224$ pixels, and only the stated parameter changes between columns. Smaller $m$ places more weight on feature similarity, so borders follow object contours and region sizes become more uneven; larger $m$ approaches a regular lattice. At small $m$, a token can also include small detached fragments, because pixels are reassigned to a neighbouring region whenever its cost is lower. A request of $K=128$ is realized as $126$ regions on the $9\times14$ seed lattice.
\appfigure{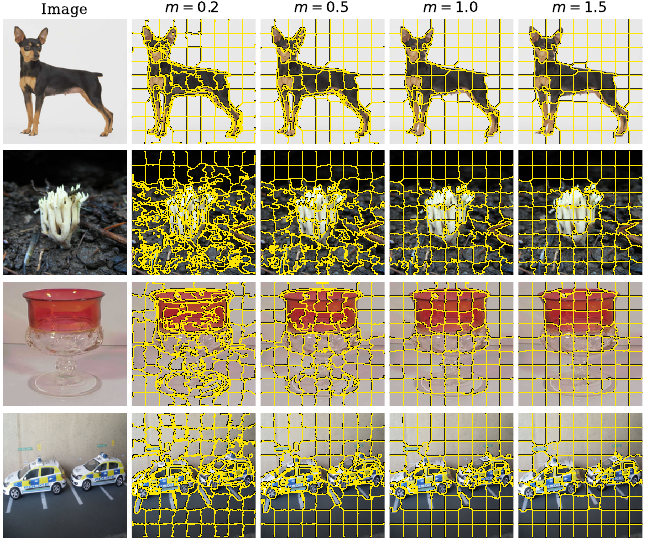}{Four images; \ours{}-S token borders at $K=81$ for $m\in\{0.2,0.5,1.0,1.5\}$.}{Effect of compactness on the \ours{}-S tokenizer at $K=81$. Only $m$ changes between columns; the checkpoint, image resolution, and token budget remain fixed.}{fig:app-compactness}
\appfigure{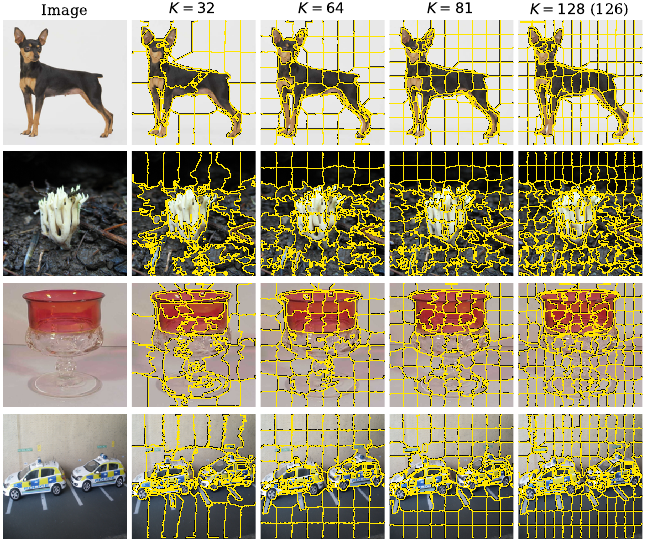}{Four images; \ours{}-S token borders at $m=0.5$ for $K\in\{32,64,81,128\}$.}{Effect of the token budget on the \ours{}-S tokenizer at $m=0.5$, on the images of Figure~\ref{fig:app-compactness}. Only $K$ changes between columns; the realized count is given in parentheses where it differs from the request.}{fig:app-token-count}

\paragraph{Attribution maps.}
Figures~\ref{fig:app-attributions-small} and~\ref{fig:app-attributions-base} compare LeGrad maps for ViT, SuiT, SPiT, and \ours{} at $224\times224$ pixels, each model using the head and start depth selected on the localization benchmark (Appendix~\ref{app:attribution}). All four models predict the annotated class on every shown image, so the explained predicted class is also the ground-truth class. The images are those on which \ours{} attains both the highest per-image binary mIoU and the highest EPG among the four models; two images already shown in the main paper are excluded. Region tokens yield maps that are constant within a token and follow object contours, whereas the patch grid produces block-shaped evidence.
\appfigure{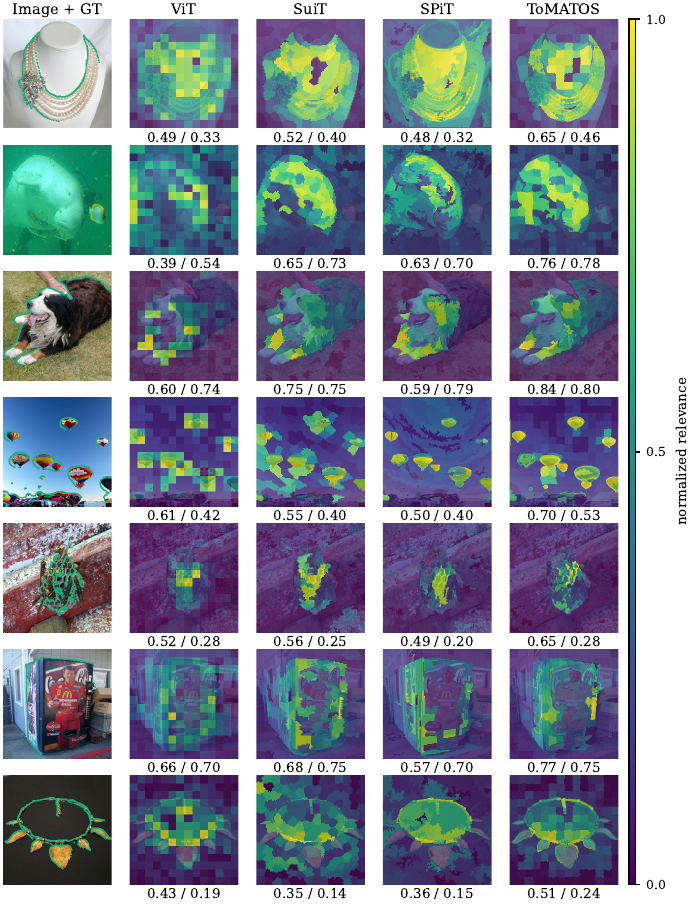}{Seven images: annotated foreground and LeGrad maps for ViT-S, SuiT-S, SPiT-S, and \ours{}-S.}{LeGrad attribution maps of the Small models. The green contour marks the annotated foreground. All maps are min--max normalized per image and shown with the same colour scale. Numbers below each map give the per-image binary mIoU and EPG.}{fig:app-attributions-small}
\appfigure{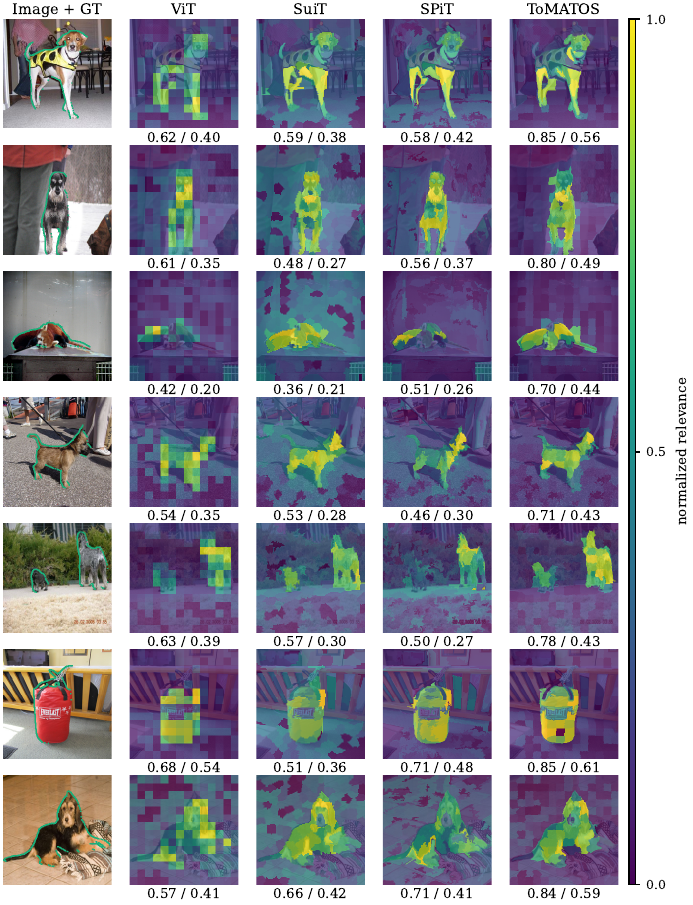}{Seven images: annotated foreground and LeGrad maps for ViT-B, SuiT-B, SPiT-B, and \ours{}-B.}{LeGrad attribution maps of the Base models, shown as in Figure~\ref{fig:app-attributions-small}. Numbers below each map give the per-image binary mIoU and EPG.}{fig:app-attributions-base}

\paragraph{Teacher and student representations.}
Figures~\ref{fig:app-teacher-student-features}--\ref{fig:app-tokencut-gallery-2} compare the Base DINO teachers with their corresponding region-token students. The feature visualizations project the last-layer features onto their first three principal components at $448\times448$ pixels, with one PCA fitted jointly on the tokens of each teacher and its student. Because each student is distilled onto its teacher's block outputs, the two share a feature space, and matching colours indicate matching feature directions. The images are those on which each student separates the annotated object along its first principal component better than its teacher, for all three teacher--student pairs. The TokenCut examples use the settings of Table~\ref{tab:app-tokencut-settings}; for each teacher, two saliency images with the largest IoU gain of the student are shown, restricted to images on which the teacher attains at least $0.3$ IoU.
\appfigure{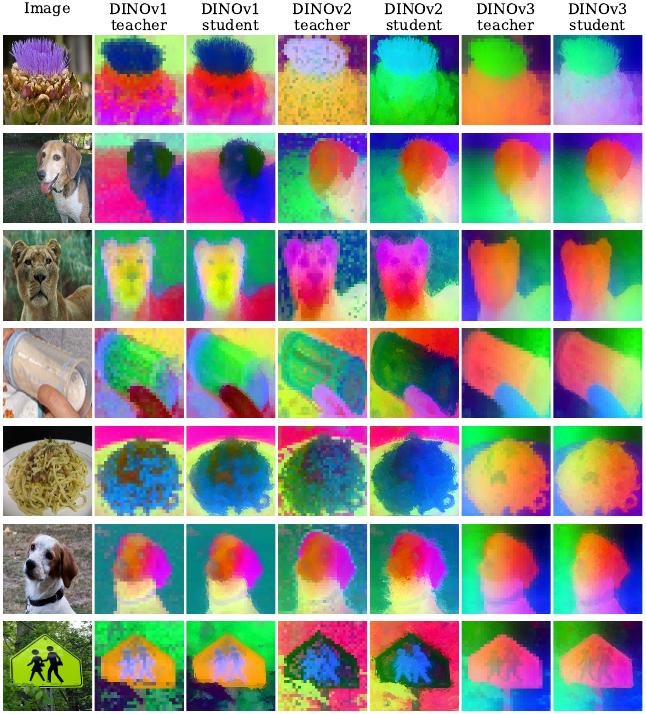}{Seven images; PCA of the DINOv1, DINOv2, and DINOv3 teachers next to their students.}{Teacher and region-student feature visualizations (Base). Teacher features are shown on their native patch grids without interpolation, and student features are mapped to pixels through their region labels. Each teacher and its student share one PCA basis and colour scaling, fitted jointly on both token sets; colours are comparable within a pair but not across pairs.}{fig:app-teacher-student-features}
\appfigure{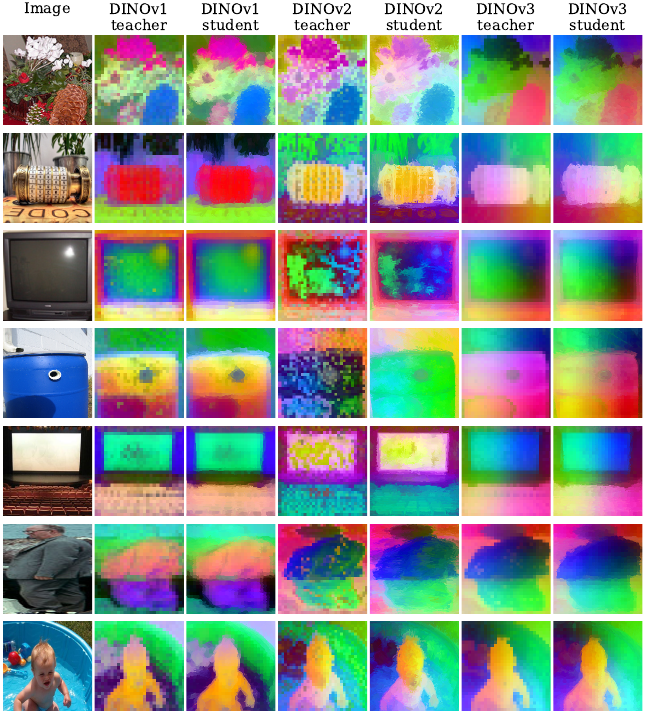}{Seven further images; PCA of the DINOv1, DINOv2, and DINOv3 teachers next to their students.}{Further teacher and region-student feature visualizations (Base), shown as in Figure~\ref{fig:app-teacher-student-features}. These images satisfy a relaxed selection: the student separates the annotated object better than its teacher on average and for at least two of the three pairs.}{fig:app-teacher-student-features-2}
\appfigure{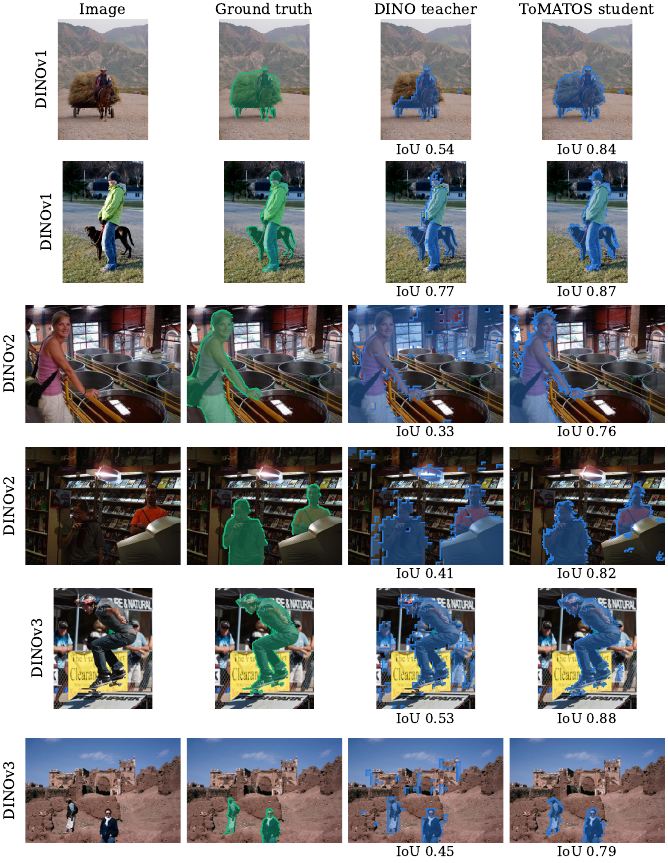}{Six saliency examples: image, ground truth, DINO teacher prediction, and distilled-student prediction.}{TokenCut predictions of the Base DINO teachers and their region-token students. Green: annotated foreground; blue: predicted foreground. Per-image IoU is given below each prediction.}{fig:app-tokencut-gallery}
\appfigure{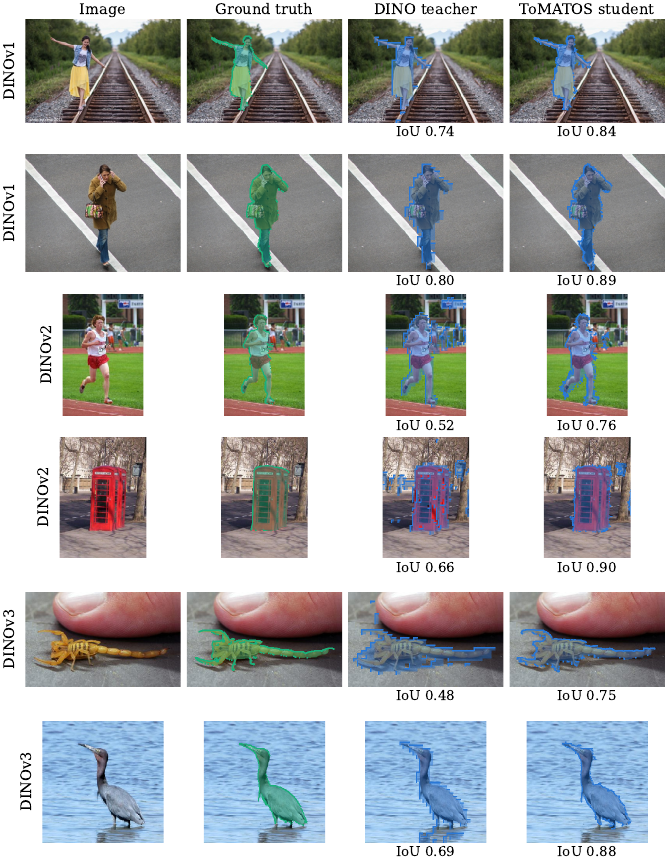}{Six further saliency examples: image, ground truth, DINO teacher prediction, and distilled-student prediction.}{Further TokenCut predictions of the Base DINO teachers and their region-token students: the next two images per teacher under the selection of Figure~\ref{fig:app-tokencut-gallery}. Green: annotated foreground; blue: predicted foreground. Per-image IoU is given below each prediction.}{fig:app-tokencut-gallery-2}

\paragraph{One-shot segmentation.}
Figures~\ref{fig:app-insid3-gallery} and~\ref{fig:app-insid3-gallery-2} show INSID3 support--query pairs from PASCAL-Part with the predictions of a Base teacher and its distilled student. The episodes are those with the largest gain of the student over its teacher, among episodes with images of at least $150$ pixels on the short side; only one DINOv3 episode meets these conditions, consistent with the lower mean IoU of the DINOv3 student.
\appfigure{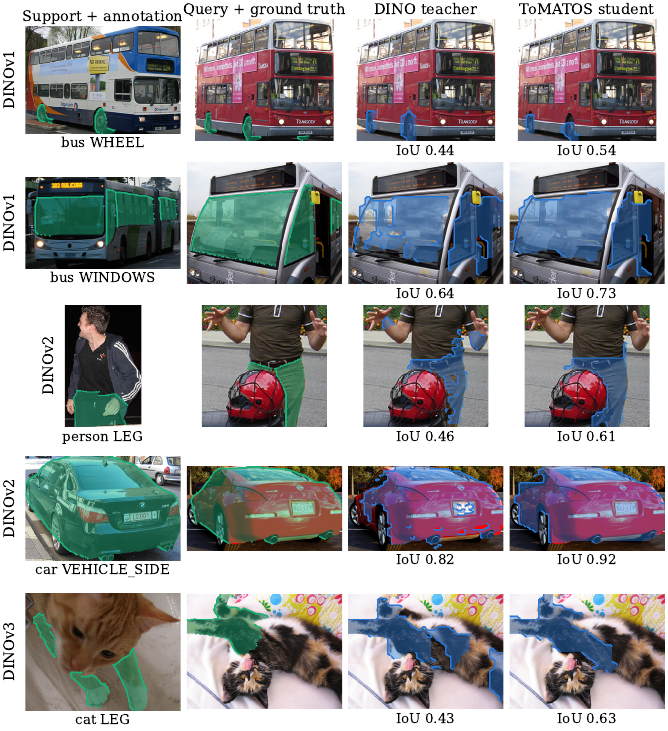}{Support image and annotation; query image and ground truth; predictions of the teacher and its distilled student.}{One-shot PASCAL-Part segmentation with INSID3 (Base encoders). Each row uses one support annotation and query image for both models. Green: support annotation and query ground truth; blue: predicted part. The part class is given below the support image and the per-episode IoU below each prediction.}{fig:app-insid3-gallery}
\appfigure{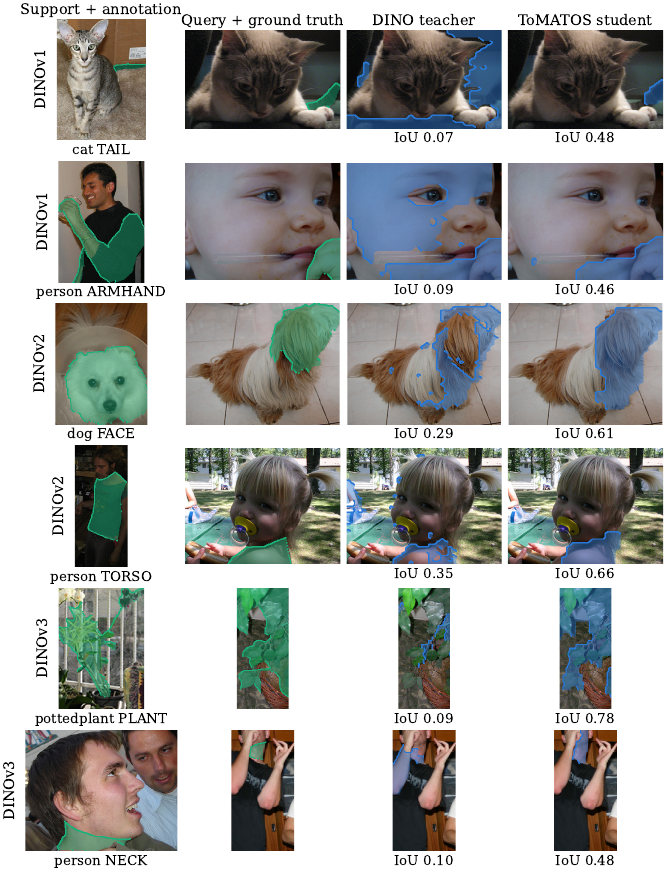}{Six further episodes: support image and annotation; query image and ground truth; predictions of the teacher and its distilled student.}{Further one-shot PASCAL-Part segmentations with INSID3 (Base encoders), two episodes per teacher with the student above its teacher, under relaxed image-size and IoU thresholds. Colours and annotations as in Figure~\ref{fig:app-insid3-gallery}.}{fig:app-insid3-gallery-2}

\section{Limitations}
\label{app:limitations}

\ours constructs content-adaptive regions that provide a more natural spatial support for visual representations. The resulting granularity depends on the token budget and compactness: a region may represent an object part, a larger coherent structure, or a background area. Consequently, region alignment should not be interpreted as a one-to-one correspondence between tokens and complete semantic objects. Our semantic-boundary evaluation measures agreement with dense reference features, whose spatial structure also depends on the reference encoder and upsampling procedure. We therefore examine multiple reference configurations and complement these measurements with downstream evaluations.

The transfer of foundation-model representations also depends on the teacher and downstream task. The observed improvements are not uniform across all teacher--student pairs, suggesting that the teacher's representation and the correspondence requirements of the task influence the benefits of region tokenization. Our evaluation focuses on classification, zero-shot and one-shot segmentation, and attribution; extending these findings to other tasks remains an opportunity for further study.

Finally, reducing the number of transformer tokens does not remove the cost of constructing dense image features and regions. The computational benefit therefore depends on input resolution, token budget, and implementation. Our efficiency results characterize the evaluated configurations rather than implying identical gains across all operating settings.

\section{Future Work}
\label{app:future-work}

An important direction is to further adapt region granularity to the input and task. While \ours provides direct control over token count, selecting the budget according to image complexity could allocate additional capacity to detailed scenes while using fewer tokens for simpler inputs. Extending training across a broader range of budgets and resolutions could further support this flexibility.

Another direction is to develop distillation objectives that more explicitly preserve cross-image correspondence alongside spatial coherence. This could improve the transfer of region representations across teacher families and dense prediction tasks. Extending region tokenization to video is also promising, where temporal consistency would allow tokens to follow coherent structures across frames.



\clearpage

%% file: sections/appendix_tables.tex
\newcommand{\AppArchitectureTable}{%
\begin{table}[tb]
\centering
\caption{\ours{} architectures. Parameter counts exclude teachers.}
\label{tab:app-architecture}
\footnotesize
\setlength{\tabcolsep}{4pt}
\renewcommand{\arraystretch}{1.12}
\begin{tabular}{@{}>{\raggedright\arraybackslash}p{0.17\linewidth}*{3}{>{\columncolor{rowhighlightlight}\raggedright\arraybackslash}p{\dimexpr0.276666\linewidth-2\tabcolsep\relax}}@{}}
\toprule
Component & \cellcolor{rowhighlight}Small classifier & \cellcolor{rowhighlight}Base classifier & \cellcolor{rowhighlight}Base student \\
\midrule
Feature extractor & Two $3\times3$ convolutions, 64 channels, full resolution & Same & Same \\
Clustering map $g_\phi$ & $1\times1$ rolling PCA, $64\rightarrow6$ & Same & Same \\
Token features $e_\psi$ & $1\times1$, $64\rightarrow D/2$ & $1\times1$, $64\rightarrow D/2$ & $1\times1$, $64\rightarrow48$ \\
Position encoding & Fourier, $\sigma=10$, added before pooling & Same & Same \\
Pooling & Soft mean $+$ hard max & Same & Box pooling, $P=8$ \\
Training tokens & $K=196$ & $K=196$ & Curriculum, $64$--$1369$ \\
Compactness & $m=0.3$ & $m=0.7$ & Curriculum, $1.3\rightarrow0.3$ \\
Transformer & $D=384$, 12 blocks, 6 heads & $D=768$, 12 blocks, 12 heads & $D=768$, 12 blocks, 12 heads, q/k norm \\
Prefix tokens & Class $+$ distillation & Class $+$ distillation & Class $+$ 4 registers \\
Attention position & None & None & 2-D RoPE at region centroids \\
Parameters & 22.1\,M & 86.7\,M & 88.5\,M \\
\bottomrule
\end{tabular}
\end{table}
}

\newcommand{\AppClassificationTrainingTable}{%
\begin{table}[tb]
\centering
\caption{ImageNet-1K classification training settings.}
\label{tab:app-classification-training}
\footnotesize
\setlength{\tabcolsep}{4pt}
\renewcommand{\arraystretch}{1.12}
\begin{tabular}{@{}>{\raggedright\arraybackslash}p{0.27\linewidth}*{2}{>{\columncolor{rowhighlightlight}\raggedright\arraybackslash}p{\dimexpr0.365\linewidth-2\tabcolsep\relax}}@{}}
\toprule
Setting & \cellcolor{rowhighlight}\ours{}-S & \cellcolor{rowhighlight}\ours{}-B \\
\midrule
Input & $224\times224$ & Same \\
Epochs (warm-up) & 100 (5) & 300 (5) \\
Initialization & Random & \rev{---} \\
Optimizer & AdamW; linear warm-up, then cosine decay & Same \\
Learning rate / weight decay & $10^{-4}$ / $0.05$ & Same \\
Hardware & $4\times$ H100 & $4\times$ H100 \\
Batch per GPU $\times$ accumulation (global) & $128\times2$ (1024) & $64\times4$ (1024) \\
Augmentation & 3-Augment (DeiT~III): random resized crop, flip, one of grayscale/solarize/blur, color jitter & Same \\
Label smoothing / drop path & $0.1$ / $0.1$ & Same \\
Knowledge distillation & Hard labels from RegNetY-16GF, $\alpha=0.5$, distillation token & Same \\
Tokens $K$ / compactness $m$ / $\tau_{\mathrm{SNIC}}$ & $196$ / $0.3$ / $0.1$ & $196$ / $0.7$ / $0.1$ \\
Flash-SNIC sweeps & 60 & 60 \\
\bottomrule
\end{tabular}
\end{table}
}

\newcommand{\AppCurriculumTable}{%
\begin{table}[tb]
\centering
\caption{Distillation curriculum. Each teacher column gives the image size $R$ and the requested region count $K$. The compactness is sampled uniformly from the stated range for every batch; $\tau_{\mathrm{SNIC}}$ is the soft-assignment temperature.}
\label{tab:app-curriculum}
\small
\setlength{\tabcolsep}{4pt}
\renewcommand{\arraystretch}{1.12}
\begin{tabular}{@{}cc*{3}{>{\columncolor{rowhighlightlight}}c}cc@{}}
\toprule
Stage & Start epoch & \cellcolor{rowhighlight}DINOv1 $(R,K)$ & \cellcolor{rowhighlight}DINOv2 $(R,K)$ & \cellcolor{rowhighlight}DINOv3 $(R,K)$ & $m$ range & $\tau_{\mathrm{SNIC}}$ \\
\midrule
1 & 0 & $128,\,64$ & $126,\,81$ & $128,\,64$ & $[1.2,1.3]$ & $0.05$ \\
2 & 5 & $192,\,144$ & $196,\,196$ & $192,\,144$ & $[1.0,1.2]$ & $0.07$ \\
3 & 11 & $256,\,256$ & $252,\,324$ & $256,\,256$ & $[0.8,1.0]$ & $0.10$ \\
4 & 18 & $384,\,576$ & $378,\,729$ & $384,\,576$ & $[0.5,0.8]$ & $0.15$ \\
5 & 26 & $384,\,\{432,576\}$ & $518,\,\{1024,1369\}$ & $512,\,\{768,1024\}$ & $[0.3,0.5]$ & $0.30$ \\
\bottomrule
\end{tabular}
\end{table}
}

\newcommand{\AppDistillationRunsTable}{%
\begin{table}[tb]
\centering
\caption{Distillation runs. An epoch is a fixed number of batches, not a pass over the data.}
\label{tab:app-distillation-runs}
\footnotesize
\setlength{\tabcolsep}{4pt}
\renewcommand{\arraystretch}{1.12}
\begin{tabular}{@{}>{\raggedright\arraybackslash}p{0.30\linewidth}*{3}{>{\columncolor{rowhighlightlight}\raggedright\arraybackslash}p{\dimexpr0.233333\linewidth-2\tabcolsep\relax}}@{}}
\toprule
Setting & \cellcolor{rowhighlight}DINOv1 student & \cellcolor{rowhighlight}DINOv2 student & \cellcolor{rowhighlight}DINOv3 student \\
\midrule
Data & YFCC15M & YFCC100M subset & YFCC100M subset \\
Hardware & $10\times$ V100S & $2\times$ H100 & $2\times$ H100 \\
Batch per GPU $\times$ accumulation (global) & $16\times4$ (640) & $32\times16$ (1024) & $32\times16$ (1024) \\
Batches per epoch & 4000 & 8000 & 8000 \\
Learning rate / weight decay / clip & $5\cdot10^{-4}$ / 0 / 1.0 & Same & Same \\
Precision & FP16 mixed & BF16 mixed & BF16 mixed \\
Crop scale & $[0.4,1.0]$ & Same & Same \\
Checkpoint epoch & 32 & 38 & 76 \\
\bottomrule
\end{tabular}
\end{table}
}

\newcommand{\AppTokenCutSettingsTable}{%
\begin{table}[tb]
\centering
\caption{TokenCut settings of the Base encoders: the block and $q$/$k$/$v$ feature of the graph, the graph threshold $\tau_{\mathrm{TC}}$, and for \ours{} the compactness $m$ and soft-assignment temperature $\tau_{\mathrm{SNIC}}$. \ours{} requests $K=1693$ regions, which the seed lattice realizes as $1681$. Negative block indices count back from the final block. \appmissing{}: not applicable.}
\label{tab:app-tokencut-settings}
\small
\setlength{\tabcolsep}{5pt}
\renewcommand{\arraystretch}{1.12}
\begin{tabular}{@{}lccccc@{}}
\toprule
Encoder & Block & Feature & $\tau_{\mathrm{TC}}$ & $m$ & $\tau_{\mathrm{SNIC}}$ \\
\midrule
DINOv1 & $-3$ & $k$ & 0.2 & \appmissing & \appmissing \\
\rowcolor{rowhighlight}
\ours{}--DINOv1 & $-2$ & $k$ & 0.6 & 1.0 & 0.1 \\
DINOv2 & $-2$ & $v$ & 0.3 & \appmissing & \appmissing \\
\rowcolor{rowhighlight}
\ours{}--DINOv2 & $-3$ & $k$ & 0.3 & 0.05 & 0.05 \\
DINOv3 & $-2$ & $v$ & 0.2 & \appmissing & \appmissing \\
\rowcolor{rowhighlight}
\ours{}--DINOv3 & $-2$ & $k$ & 0.5 & 1.0 & 0.1 \\
\bottomrule
\end{tabular}
\end{table}
}

\newcommand{\AppInsidSettingsTable}{%
\begin{table}[tb]
\centering
\caption{INSID3 settings of the Base encoders: clustering threshold $\tau$ and merge threshold. For \ours{}: region count $K$, compactness $m$, and soft-assignment temperature $\tau_{\mathrm{SNIC}}$. \appmissing{}: not applicable.}
\label{tab:app-insid3-settings}
\small
\setlength{\tabcolsep}{4pt}
\renewcommand{\arraystretch}{1.12}
\begin{tabular}{@{}lccccc@{}}
\toprule
Encoder & $\tau$ & Merge & $K$ & $m$ & $\tau_{\mathrm{SNIC}}$ \\
\midrule
DINOv1 & 0.5 & 0.1 & \appmissing & \appmissing & \appmissing \\
\rowcolor{rowhighlight}
\ours{}--DINOv1 & 0.8 & 0.1 & 1024 & 0.5 & 0.3 \\
DINOv2 & 0.8 & 0.1 & \appmissing & \appmissing & \appmissing \\
\rowcolor{rowhighlight}
\ours{}--DINOv2 & 0.8 & 0.1 & 1600 & 0.5 & 0.1 \\
DINOv3 & 0.8 & 0.2 & \appmissing & \appmissing & \appmissing \\
\rowcolor{rowhighlight}
\ours{}--DINOv3 & 0.8 & 0.2 & 1024 & 0.5 & 0.1 \\
\bottomrule
\end{tabular}
\end{table}
}

\newcommand{\AppDatasetsTable}{%
\begin{table}[tb]
\centering
\caption{Datasets.}
\label{tab:app-datasets}
\footnotesize
\setlength{\tabcolsep}{4pt}
\renewcommand{\arraystretch}{1.12}
\begin{tabular}{@{}>{\raggedright\arraybackslash}p{0.33\linewidth}>{\raggedright\arraybackslash}p{0.28\linewidth}>{\raggedright\arraybackslash}p{\dimexpr0.39\linewidth-4\tabcolsep\relax}@{}}
\toprule
Dataset & Split and size & Used for \\
\midrule
ImageNet-1K & train 1.28\,M; val 50{,}000 & classification, kNN bank, faithfulness \\
ImageNet-ReaL & val 50{,}000 (relabeled) & classification \\
ImageNet-v2 & matched frequency, 10{,}000 & classification \\
ImageNet-Segmentation~\citep{guillaumin2014imagenet} & 4{,}276 images, 445 synsets & attribution localization, semantic boundaries \\
ECSSD / DUTS-TE / DUT-OMRON & 1{,}000 / 5{,}019 / 5{,}168 & TokenCut \\
PASCAL-Part & 4 folds $\times$ 959 episodes & INSID3 \\
YFCC15M & unlabeled & distillation \\
\bottomrule
\end{tabular}
\end{table}
}

\newcommand{\AppBoundaryTable}{%
\begin{table}[tb]
\centering
\caption{Semantic-boundary precision (P), recall (R) and F-score (F) against TIPSv2-L/14 features upsampled with AnyUp, at both evaluation resolutions. \ours{} uses $m=0.3$. SPiT is listed at the merge level whose token count is within 30\% of the budget; \appmissing{}: no such level. Bold: best of the four tokenizers per budget.}
\label{tab:app-boundary}
\small
\setlength{\tabcolsep}{3pt}
\renewcommand{\arraystretch}{1.12}
\begin{tabular}{@{}r*{3}{>{\columncolor{rowhighlight}}c}*{9}{c}@{}}
\toprule
 & \multicolumn{3}{>{\columncolor{rowhighlight}}c}{\ours{}} & \multicolumn{3}{c}{SuiT} & \multicolumn{3}{c}{SPiT} & \multicolumn{3}{c}{Patch grid} \\
\cmidrule(lr){2-4}\cmidrule(lr){5-7}\cmidrule(lr){8-10}\cmidrule(lr){11-13}
Budget & P & R & F & P & R & F & P & R & F & P & R & F \\
\midrule
\multicolumn{13}{@{}l}{\emph{$224\times224$}} \\
49 & \textbf{.510} & .822 & \textbf{.628} & .509 & .741 & .601 & .493 & \textbf{.833} & .616 & .359 & .316 & .334 \\
98 & \textbf{.481} & \textbf{.894} & \textbf{.625} & .469 & .835 & .598 & \appmissing & \appmissing & \appmissing & .354 & .446 & .392 \\
196 & \textbf{.456} & .932 & \textbf{.611} & .435 & .917 & .588 & .425 & \textbf{.955} & .585 & .349 & .594 & .437 \\
392 & \textbf{.424} & \textbf{.974} & \textbf{.589} & .410 & .969 & .574 & \appmissing & \appmissing & \appmissing & .346 & .774 & .475 \\
784 & \textbf{.395} & .995 & \textbf{.564} & .383 & \textbf{.996} & .551 & .385 & \textbf{.996} & .552 & .343 & .932 & .499 \\
\midrule
\multicolumn{13}{@{}l}{\emph{$384\times384$}} \\
144 & \textbf{.461} & .792 & \textbf{.582} & .450 & .728 & .554 & .435 & \textbf{.819} & .564 & .326 & .329 & .325 \\
288 & \textbf{.437} & \textbf{.861} & \textbf{.578} & .420 & .818 & .553 & \appmissing & \appmissing & \appmissing & .322 & .451 & .373 \\
576 & \textbf{.410} & .908 & \textbf{.564} & .393 & .902 & .545 & .386 & \textbf{.946} & .545 & .320 & .603 & .416 \\
1152 & \textbf{.384} & \textbf{.963} & \textbf{.547} & .375 & .958 & .537 & \appmissing & \appmissing & \appmissing & .317 & .774 & .447 \\
\bottomrule
\end{tabular}
\end{table}
}

\newcommand{\AppBoundaryRobustnessTable}{%
\begin{table}[tb]
\centering
\caption{SB-F for different reference encoders and upsamplers, at 196 tokens ($224\times224$) and 576 tokens ($384\times384$). TIPSv2-L/14 and DINOv2-L/14 (with registers) see the image at 448 pixels and DINOv3-L/16 at 512 pixels, so every reference starts from a $32\times32$ grid. \ours{} uses $m=0.3$. Bold: best per row.}
\label{tab:app-boundary-robustness}
\small
\setlength{\tabcolsep}{5pt}
\renewcommand{\arraystretch}{1.12}
\begin{tabular}{@{}llc>{\columncolor{rowhighlight}}cccc@{}}
\toprule
Reference & Upsampler & Resolution & \ours{} & SuiT & SPiT & Patch grid \\
\midrule
TIPSv2-L & AnyUp & 224 & \textbf{0.611} & 0.588 & 0.585 & 0.437 \\
TIPSv2-L & AnyUp & 384 & \textbf{0.564} & 0.545 & 0.545 & 0.416 \\
TIPSv2-L & bilinear & 224 & \textbf{0.395} & 0.381 & 0.392 & 0.336 \\
TIPSv2-L & bilinear & 384 & 0.302 & 0.297 & \textbf{0.307} & 0.276 \\
DINOv3-L & AnyUp & 224 & \textbf{0.600} & 0.577 & 0.573 & 0.428 \\
DINOv3-L & AnyUp & 384 & \textbf{0.552} & 0.534 & 0.532 & 0.407 \\
DINOv3-L & bilinear & 224 & \textbf{0.389} & 0.370 & 0.374 & 0.305 \\
DINOv3-L & bilinear & 384 & \textbf{0.304} & 0.293 & 0.301 & 0.254 \\
DINOv2-L-reg & AnyUp & 224 & \textbf{0.618} & 0.594 & 0.593 & 0.443 \\
DINOv2-L-reg & AnyUp & 384 & \textbf{0.570} & 0.551 & 0.552 & 0.422 \\
DINOv2-L-reg & bilinear & 224 & 0.440 & 0.429 & \textbf{0.441} & 0.395 \\
DINOv2-L-reg & bilinear & 384 & 0.335 & 0.333 & \textbf{0.339} & 0.319 \\
\bottomrule
\end{tabular}
\end{table}
}

\newcommand{\AppMaskMetricsTable}{%
\begin{table}[tb]
\centering
\caption{Partition quality against the ImageNet-Segmentation masks at 224 pixels: boundary recall (BR, 2-pixel tolerance) and precision (BP), under-segmentation error (UE), achievable segmentation accuracy (ASA), and the foreground IoU obtained by labeling every token with its majority class. Realized token counts in parentheses.}
\label{tab:app-mask-metrics}
\small
\setlength{\tabcolsep}{5pt}
\renewcommand{\arraystretch}{1.12}
\begin{tabular}{@{}lccccc@{}}
\toprule
Tokenizer (tokens) & BR $\uparrow$ & BP $\uparrow$ & UE $\downarrow$ & ASA $\uparrow$ & FG IoU $\uparrow$ \\
\midrule
\rowcolor{rowhighlight}
\ours{}, $m=0.3$ (49) & 0.786 & 0.138 & 0.110 & 0.945 & 0.760 \\
SuiT (47) & 0.699 & 0.140 & 0.108 & 0.946 & 0.763 \\
SPiT, level 5 (49) & 0.799 & 0.135 & 0.104 & 0.948 & 0.770 \\
Patch $7\times7$ (49) & 0.323 & 0.099 & 0.164 & 0.918 & 0.668 \\
\midrule
\rowcolor{rowhighlight}
\ours{}, $m=0.3$ (196) & 0.897 & 0.119 & 0.069 & 0.966 & 0.845 \\
SuiT (193) & 0.866 & 0.113 & 0.069 & 0.965 & 0.843 \\
SPiT, level 4 (203) & 0.927 & 0.112 & 0.069 & 0.965 & 0.844 \\
Patch $14\times14$ (196) & 0.595 & 0.094 & 0.091 & 0.955 & 0.800 \\
\midrule
\rowcolor{rowhighlight}
\ours{}, $m=0.3$ (784) & 0.989 & 0.103 & 0.042 & 0.979 & 0.901 \\
SuiT (773) & 0.988 & 0.100 & 0.044 & 0.978 & 0.897 \\
SPiT, level 3 (834) & 0.990 & 0.102 & 0.045 & 0.978 & 0.895 \\
\bottomrule
\end{tabular}
\end{table}
}

\newcommand{\AppTeacherRegionsTable}{%
\begin{table}[tb]
\centering
\caption{TokenCut IoU on ECSSD ($\times100$) with each frozen teacher's own features pooled onto \ours{} regions. The regions come from the corresponding distilled student's tokenizer. Block, feature and graph threshold are those of the teacher's patch row. $K=1693$ is realized as 1681 regions. The last row is the distilled student with its own settings. Bold: highest IoU in each column.}
\label{tab:app-teacher-regions}
\small
\setlength{\tabcolsep}{6pt}
\renewcommand{\arraystretch}{1.12}
\begin{tabular}{@{}lccc@{}}
\toprule
Tokens & DINOv1-B & DINOv2-B & DINOv3-B \\
\midrule
Teacher patches & 77.05 & 64.55 & 72.90 \\
\rowcolor{rowhighlightlight}
Regions, $K=576$ & 76.04 & 62.55 & 71.32 \\
\rowcolor{rowhighlightlight}
Regions, $K=1024$ & 77.63 & 67.89 & 72.43 \\
\rowcolor{rowhighlightlight}
Regions, $K=1296$ & 77.88 & 68.83 & 72.41 \\
\rowcolor{rowhighlightlight}
Regions, $K=1693$ & 78.27 & 69.08 & 72.94 \\
\midrule
\rowcolor{rowhighlight}
Distilled student & \textbf{78.66} & \textbf{74.84} & \textbf{77.10} \\
\bottomrule
\end{tabular}
\end{table}
}

\newcommand{\AppInsidFoldsTable}{%
\begin{table}[tb]
\centering
\caption{INSID3 one-shot foreground IoU ($\times100$) on PASCAL-Part, per fold (959 episodes each). Only self-supervised teachers and their distilled students are included. Bold: the better mean of each teacher--student pair.}
\label{tab:app-insid3-folds}
\small
\setlength{\tabcolsep}{5pt}
\renewcommand{\arraystretch}{1.12}
\begin{tabular}{@{}lccccc@{}}
\toprule
Encoder & Fold 0 & Fold 1 & Fold 2 & Fold 3 & Mean \\
\midrule
DINOv1 & 39.24 & 58.84 & 35.22 & 57.10 & 47.60 \\
\rowcolor{rowhighlight}
\ours{}--DINOv1 & 40.05 & 60.33 & 36.51 & 59.87 & \textbf{49.19} \\
\midrule
\rev{DINOv2 (no registers)} & 52.91 & 49.44 & 43.23 & 56.24 & 50.45 \\
\rowcolor{rowhighlight}
\ours{}--DINOv2 & 48.82 & 58.14 & 44.91 & 57.94 & \textbf{52.45} \\
\midrule
DINOv3 & 58.57 & 50.10 & 51.21 & 63.31 & \textbf{55.80} \\
\rowcolor{rowhighlight}
\ours{}--DINOv3 & 51.87 & 49.21 & 46.14 & 59.75 & 51.74 \\
\midrule
SuiT-DINO & 27.65 & 36.30 & 27.55 & 31.50 & 30.75 \\
\rowcolor{rowhighlight}
\ours{}--SuiT-DINO & 32.15 & 42.57 & 30.82 & 36.14 & \textbf{35.42} \\
\bottomrule
\end{tabular}
\end{table}
}
\newcommand{\AppInferenceControls}{%
\begin{table*}[t]
\centering\small
\caption{\rev{Batch-one latency (ms) and batch-64 throughput (images/s), 224 pixels on one V100S. SuiT is evaluated at its released setting for both accuracy and timing. Each pair compares eager FP32 with the fastest measured implementation for that model and batch size.}}
\label{tab:app-fastest-paths}
\begin{revisionblock}
\setlength{\tabcolsep}{4pt}
\renewcommand{\arraystretch}{1.08}
\resizebox{\linewidth}{!}{%
\begin{tabular}{@{}llrrrr@{}}
\toprule
Encoder & Size & Eager ms & Fastest ms & Eager img/s & Fastest img/s \\
\midrule
DeiT & S & 4.3 & 1.9 & 1090 & 3598 \\
Distilled DeiT & S & 4.5 & 2.0 & 1082 & 3532 \\
\ours{} & S & 12.4 & 3.6 & 256 & 707 \\
SuiT & S & 11.5 & 11.5 & 238 & 291 \\
SPiT & S & 32.7 & 32.7 & 379 & 379 \\
$\partial$HT reproduction & S & 77.1 & 77.1 & 156 & 246 \\
DeiT & B & 5.5 & 3.1 & 327 & 1340 \\
Distilled DeiT & B & 5.7 & 3.5 & 325 & 1347 \\
\ours{} & B & 14.6 & 5.0 & 142 & 466 \\
SuiT & B & 12.7 & 12.7 & 135 & 205 \\
SPiT & B & 34.3 & 34.3 & 206 & 206 \\
\bottomrule
\end{tabular}}
\end{revisionblock}
\end{table*}
}

\newcommand{\AppMatchedTokenTable}{%
\begin{table*}[t]
\centering\small
\caption{\rev{TokenCut IoU under matched distillation and token budgets. $K$ gives realized token counts. Bold compares the two students. DINOv1 is shown at its original operating point.}}
\label{tab:app-matched-token}
\begin{revisionblock}
\setlength{\tabcolsep}{4pt}
\begin{tabular}{@{}llrccc@{}}
\toprule
Teacher family & Encoder & $K$ & ECSSD & DUTS-TE & DUT-OMRON \\
\midrule
DINOv1 & Teacher & 1296 & 77.05 & 62.03 & 56.14 \\
 & \ours{} student & 1681 & 78.66 & 63.67 & 57.84 \\
\midrule
DINOv2 w/ registers & Teacher & 1681 & 64.35 & 48.41 & 42.20 \\
 & Patch student & 1681 & 68.69 & 55.07 & 47.89 \\
 & \ours{} student & 1681 & \textbf{74.88} & \textbf{55.97} & \textbf{49.30} \\
\midrule
DINOv3 & Teacher & 1296 & 72.90 & 57.35 & 48.46 \\
 & Patch student & 1296 & 73.75 & 59.11 & 50.05 \\
 & \ours{} student & 1296 & \textbf{76.50} & \textbf{63.70} & \textbf{52.40} \\
\bottomrule
\end{tabular}
\end{revisionblock}
\end{table*}
}

\newcommand{\AppBilateralTable}{%
\begin{table*}[t]
\centering\small
\caption{\rev{TokenCut IoU before and after bilateral refinement. The DINOv2 teacher shown here has no registers. For DINOv3, the patch student uses 1296 tokens and the region student 1681.}}
\label{tab:app-bilateral}
\begin{revisionblock}
\setlength{\tabcolsep}{4pt}
\renewcommand{\arraystretch}{1.08}
\resizebox{\linewidth}{!}{%
\begin{tabular}{@{}lrrrrrr@{}}
\toprule
Encoder & ECSSD & +BS & DUTS-TE & +BS & DUT-OMRON & +BS \\
\midrule
DINOv1 teacher & 77.05 & 80.08 & 62.03 & 67.08 & 56.14 & 62.96 \\
DINOv1 \ours{} & 78.66 & 79.26 & 63.67 & 65.98 & 57.84 & 62.75 \\
DINOv2 teacher & 64.55 & 72.80 & 51.78 & 60.91 & 43.80 & 52.77 \\
DINOv2 patch student & 68.69 & 77.25 & 55.07 & 65.65 & 47.89 & 58.08 \\
DINOv2 \ours{} & 74.84 & 78.29 & 55.95 & 62.26 & 49.28 & 55.77 \\
DINOv3 teacher & 72.90 & 77.49 & 57.35 & 63.30 & 48.46 & 55.09 \\
DINOv3 patch student & 73.75 & 78.09 & 59.11 & 65.63 & 50.05 & 58.26 \\
DINOv3 \ours{} & 77.10 & 78.38 & 64.58 & 67.23 & 52.90 & 59.03 \\
\bottomrule
\end{tabular}}
\end{revisionblock}
\end{table*}
}

\newcommand{\AppMergingTable}{%
\begin{table*}[t]
\centering\small
\caption{\rev{ECSSD whole-mask IoU and mask boundary F-score for post-hoc merging and learned region tokenization. Grid denotes the full teacher grid before reduction.}}
\label{tab:app-merging}
\begin{revisionblock}
\setlength{\tabcolsep}{4pt}
\renewcommand{\arraystretch}{1.08}
\resizebox{\linewidth}{!}{%
\begin{tabular}{@{}lrrrrrrrrr@{}}
\toprule
Teacher & $K$ & Grid IoU & ToMe & $k$-means & \ours{} & Grid F & ToMe & $k$-means & \ours{} \\
\midrule
DINOv1 & 576 & 77.1 & 75.9 & 76.5 & 75.7 & 60.7 & 60.3 & 58.7 & 66.8 \\
DINOv1 & 1024 & 77.1 & 75.5 & 76.9 & 77.7 & 60.7 & 60.6 & 60.1 & 70.6 \\
DINOv2 & 576 & 64.6 & 46.6 & 46.5 & 70.6 & 41.6 & 30.9 & 29.5 & 59.2 \\
DINOv2 & 1024 & 64.6 & 59.8 & 49.1 & 73.4 & 41.6 & 38.6 & 32.3 & 62.4 \\
DINOv3 & 576 & 72.9 & 72.2 & 72.5 & 72.9 & 59.5 & 60.0 & 59.2 & 66.7 \\
DINOv3 & 1024 & 72.9 & 71.6 & 73.1 & 75.8 & 59.5 & 59.8 & 59.4 & 71.0 \\
\bottomrule
\end{tabular}}
\end{revisionblock}
\end{table*}
}

\newcommand{\AppBudgetSweep}{%
\begin{table*}[t]
\centering\small
\caption{\rev{Inference-only sweeps. Classification uses ImageNet-1K top-1. Dense entries give unrefined ECSSD TokenCut IoU. }}
\label{tab:app-budget-sweeps}
\begin{revisionblock}
\setlength{\tabcolsep}{4pt}
\renewcommand{\arraystretch}{1.08}
\resizebox{\linewidth}{!}{%
\begin{tabular}{@{}lrrrrr@{}}
\toprule
Classification budget & 49 & 98 & 196 & 294 & 392 \\
\midrule
\ours{}-S & 60.79 & 77.51 & 81.24 & 81.38 & 80.69 \\
\ours{}-B & 67.31 & 80.14 & 82.66 & 82.78 & 82.21 \\
Dense token count & 576 & 1024 & 1296 & 1681 & 2304 \\
DINOv1 student & 75.7 & 77.7 & 78.4 & 78.7 & 79.0 \\
DINOv2 student & 70.6 & 73.3 & 74.1 & 74.8 & 75.6 \\
DINOv3 student & 73.0 & 75.8 & 76.5 & 77.1 & 77.7 \\
\bottomrule
\end{tabular}}
\end{revisionblock}
\end{table*}
}

\newcommand{\AppInsidControls}{%
\begin{table*}[t]
\centering\small
\caption{\rev{INSID3 foreground IoU averaged over four folds. The two patch columns evaluate the same checkpoint with its own settings and with those of the region student.}}
\label{tab:app-insid3-controls}
\begin{revisionblock}
\setlength{\tabcolsep}{4pt}
\renewcommand{\arraystretch}{1.08}
\resizebox{\linewidth}{!}{%
\begin{tabular}{@{}lrrrr@{}}
\toprule
Teacher family & Teacher & Patch (own) & Patch (region settings) & \ours{} \\
\midrule
DINOv2 w/ registers & 52.24 & 47.44 & 50.34 & 52.45 \\
DINOv3 & 55.80 & 48.57 & 49.41 & 51.74 \\
\bottomrule
\end{tabular}}
\end{revisionblock}
\end{table*}
}